\pdfoutput=1
\ifdefined\pdfminorversion
\fi
\documentclass[
  aps,
  physrev,
  reprint,
  superscriptaddress,
  amsmath,
  amssymb,
  floatfix
]{revtex4-2}

\usepackage{utils/utils}

\begin{document}

\title{SEE: Size-Extrapolative Efficient Geometric Model for Structure Prediction of Amorphous Materials}

\author{Anyi Li}
\RUCaffiliations

\author{Jiacheng Cen}
\RUCaffiliations

\author{Ning Lin}
\RUCaffiliations

\author{Xingyu Wang}
\affiliation{Eastern Institute for Advanced Study, Eastern Institute of Technology, Ningbo, China}
\affiliation{School of Materials Science and Engineering, Eastern Institute of Technology, Ningbo, China}
\affiliation{Ningbo Key Laboratory of All-Solid-State Battery, Eastern Institute of Technology, Ningbo, China}
\affiliation{Zhejiang Key Laboratory of All-Solid-State Battery, Eastern Institute of Technology, Ningbo, China}
\affiliation{Ningbo Institute of Digital Twin, Eastern Institute of Technology, Ningbo, China}

\author{Junyi Yue}
\affiliation{Eastern Institute for Advanced Study, Eastern Institute of Technology, Ningbo, China}
\affiliation{School of Materials Science and Engineering, Eastern Institute of Technology, Ningbo, China}
\affiliation{Ningbo Key Laboratory of All-Solid-State Battery, Eastern Institute of Technology, Ningbo, China}
\affiliation{Zhejiang Key Laboratory of All-Solid-State Battery, Eastern Institute of Technology, Ningbo, China}
\affiliation{Department of Physics and Materials, The Hong Kong Polytechnic University, Hong Kong, China}

\author{Jianwen Liang}
\affiliation{Eastern Institute for Advanced Study, Eastern Institute of Technology, Ningbo, China}
\affiliation{School of Materials Science and Engineering, Eastern Institute of Technology, Ningbo, China}
\affiliation{Ningbo Key Laboratory of All-Solid-State Battery, Eastern Institute of Technology, Ningbo, China}
\affiliation{Zhejiang Key Laboratory of All-Solid-State Battery, Eastern Institute of Technology, Ningbo, China}

\author{Wenbing Huang}
\email[Corresponding author: ]{hwenbing@ruc.edu.cn}
\RUCaffiliations
\affiliation{Beijing Academy of Artificial Intelligence, Beijing, China}

\date{\today}

\begin{abstract}
Generative models have transformed crystalline structure prediction by exploiting periodicity, which enables compact representations through repeating unit cells.
In contrast, amorphous materials lack such periodicity and must be represented by explicit large-scale atomic realizations, making size extrapolation, the ability to learn transferable structural principles from small systems and generalize to substantially larger ones, the central challenge for generative modeling of amorphous structures.
We propose \Ours, a generative model built on a unified locality principle.
A hierarchical geometric architecture combines cutoff-based message passing for recurring local structural motifs with global attention through sparse virtual nodes for long-range communication.
Both components operate at fixed physical length scales, enabling the model to preserve transferable structural rules across system sizes while maintaining computational efficiency.
To align the learning objective with this principle, we introduce an element-wise local optimal transport coupling that restricts atom matching to chemically compatible local neighborhoods.
Since amorphous materials admit multiple valid configurations for the same composition, we construct dedicated benchmarks with distributional metrics that evaluate structural fidelity at the ensemble level.
Extensive experiments show that \Ours outperforms diverse baselines in structural fidelity and agreement with reference energy and force distributions at large extrapolated sizes, while achieving substantial inference speedups, with increasingly pronounced advantages as system sizes grow.
Our code is available at \href{https://github.com/GLAD-RUC/SEE}{\texttt{https://github.com/GLAD-RUC/SEE}}.
\end{abstract}


\maketitle

\section{Introduction}
\label{sec:introduction}

Generative models have recently achieved remarkable progress in AI for materials science, enabling advances in tasks such as material structure prediction and materials discovery~\citep{gnome, diffcsp, mattergen, flowmm, elements}. However, this progress has been highly uneven across different classes of materials. Crystalline solids, characterized by long-range periodic order, have received the majority of attention because their structures can be compactly represented by a single repeating unit cell. This periodicity not only simplifies structural representation, but also enables efficient generation and evaluation at arbitrary system sizes. In contrast, amorphous materials, which play critical roles in emerging technologies such as energy storage and electronic devices~\citep{grady2020emerging, wuttig2007phase}, lack long-range periodic order. Consequently, generative modeling of amorphous structures remains largely underexplored, with only a limited number of recent studies~\citep{dm2, chen2026physical}.

\begin{figure}[tbp]
    \centering
    \input{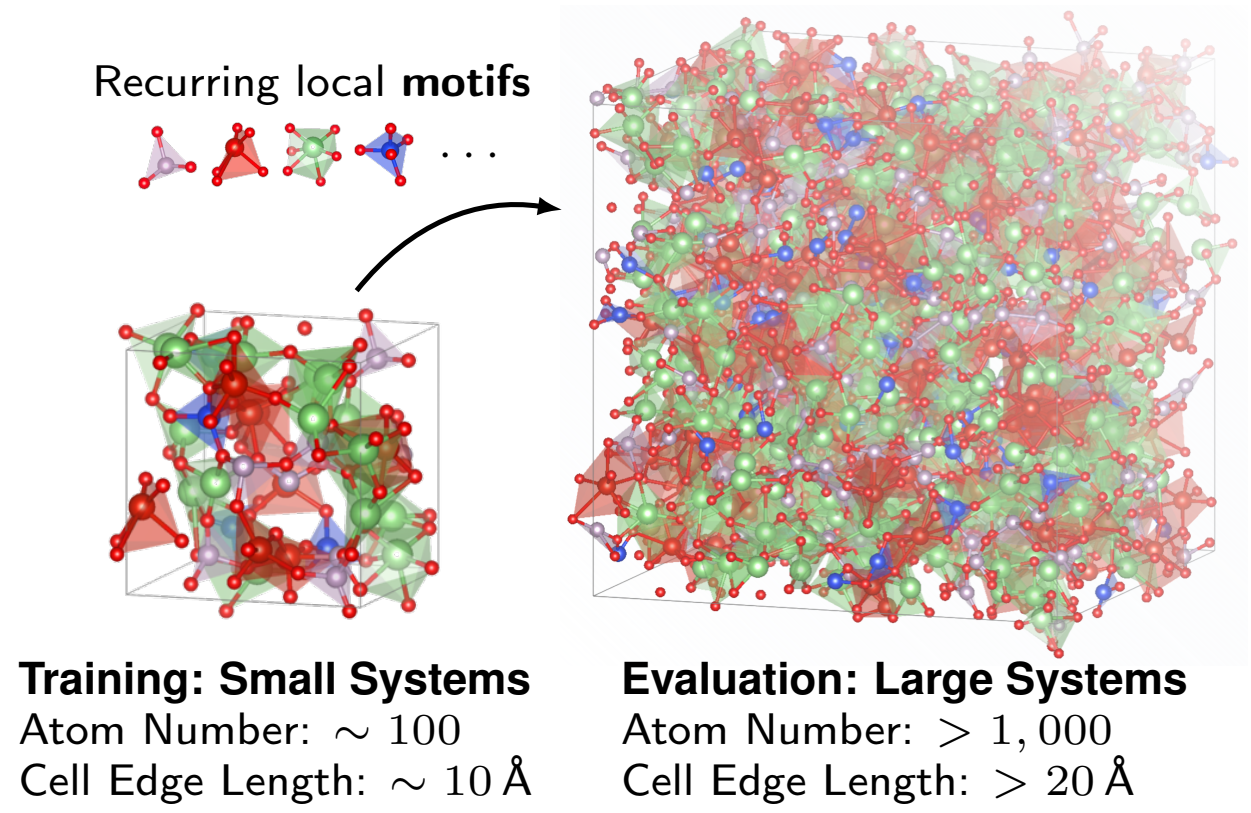}
    \caption{Overview of our task: predict valid amorphous structures at system sizes far beyond training.}
    \label{fig:teaser_size_ood}
\end{figure}

Obtaining representative amorphous structures through either experiments or simulations is challenging and expensive, motivating the development of data-driven approaches to amorphous structure prediction. Nevertheless, existing generative models developed for crystalline materials~\citep{cdvae, diffcsp, mattergen, flowmm} cannot be directly transferred to amorphous systems because of two fundamental challenges. First, amorphous materials lack the periodicity-based shortcut available to crystals. Whereas a crystal can be fully specified by a compact unit cell and reconstructed at larger sizes through exact periodic tiling, an amorphous structure must be represented by an explicit atomic realization, often containing a large number of atoms to capture structural disorder and correlations. Small amorphous structures are relatively affordable to obtain through simulation, but they cannot be directly replicated to produce valid large-scale realizations, while generating sufficiently large structures from first principles remains computationally prohibitive. An effective amorphous structure predictor must therefore learn transferable structural principles from small systems and generalize them to substantially larger ones, as shown in \cref{fig:teaser_size_ood}, a capability we refer to as \emph{size extrapolation}. Moreover, the model must remain computationally efficient when generating large-scale amorphous structures.
Second, amorphous structure prediction is inherently one-to-many: the same composition may yield multiple distinct yet physically valid non-equilibrium configurations, depending on thermal history and kinetic pathways. This violates the single-target assumption commonly used in crystal generative models, where samples are matched against one or a few known structures. Therefore, amorphous generative modeling requires objectives that capture a distribution of valid configurations rather than penalizing deviations from a single reference.

To address these challenges, we propose \Ours, a generative model built around a unified \emph{locality principle}. For the first challenge of efficient size extrapolation, we exploit the observation that, although amorphous materials lack long-range periodic order, their local environments are composed of recurring structural motifs whose statistics are approximately invariant to system size. Structural rules learned from small systems can therefore be transferred to substantially larger ones. We instantiate this insight through a hierarchical geometric architecture: cutoff-based message passing captures and reuses local structural patterns, while a sparse set of virtual nodes efficiently propagates information over longer ranges. Because both components operate at fixed physical length scales rather than on a fixed number of atoms, \Ours maintains computational efficiency while extrapolating to system sizes far beyond those observed during training. For the second challenge of one-to-many generation, \Ours learns a conditional distribution over plausible structures instead of predicting a single deterministic configuration. However, training such a model requires coupling generated atoms with reference atoms, and conventional globally optimal couplings may match atoms across arbitrarily long distances, conflicting with the locality assumed by the model. We therefore introduce an element-wise local optimal transport coupling that restricts atom matching to chemically compatible local neighborhoods, aligning the learning objective with the same locality principle used in the architecture. Finally, because amorphous materials have no unique ground-truth structure, we construct a dedicated benchmark with distributional metrics that evaluate whether generated structures reproduce the structural statistics of valid amorphous ensembles.

In summary, this work makes the following contributions:
\begin{itemize}
    \item \textbf{New Task.} We formalize \emph{size extrapolation} for amorphous structure prediction as the ability of a model trained on small-scale structures to remain accurate and efficient when applied to substantially larger systems.
    \item \textbf{Novel Model.} We propose \Ours, a size-extrapolative and efficient geometric model that combines local message passing with global attention via virtual nodes, together with an element-wise local optimal transport training objective.
    \item \textbf{Extensive Experiments.} We construct two benchmarks together with distributional metrics tailored to amorphous structures. Extensive evaluations demonstrate SEE's advantages in structural fidelity and agreement with reference energy and force distributions at large extrapolated sizes.
\end{itemize}

\section{Related Work}
\label{sec:related_work}

\textbf{Amorphous Materials Modeling.}\quad
Constructing atomic-scale models of amorphous materials remains challenging due to the absence of periodicity and long-range structural order. Optimization-based approaches~\citep{wooten1985computer} rely on handcrafted geometric constraints, reconstruction-based approaches such as Reverse Monte Carlo~\citep{mcgreevy1988reverse} require system-specific experimental target data, and physics-based melt-quench simulations~\citep{van1990force,deringer2017machine,deringer2018realistic} are computationally expensive at scale. These limitations motivate generative approaches that learn the underlying distribution of amorphous configurations and enable efficient sampling across compositions and system sizes.

\textbf{Generative Material Structure Prediction.}\quad
Generative models have recently become a powerful tool for materials structure generation, especially in crystal structure prediction (CSP). Representative methods~\citep{cdvae,diffcsp,flowmm,mattergen, dao} generate periodic crystal structures by modeling composition, atomic coordinates, and cell geometry, but assume a composition maps to one or a few thermodynamically stable polymorphs and evaluate against a known ground-truth crystal via match rate and RMSD. This assumption does not hold for amorphous materials, whose structures are statistically defined rather than uniquely matchable (\cref{sec:preliminaries}). Existing generative models for amorphous and disordered systems~\citep{dm2,chen2026physical,kwon2024spectroscopy,dmflow} often rely on additional conditioning inputs, such as processing history or experimental signals. They are typically demonstrated on chemically simple systems with limited element diversity.
Composition-conditioned amorphous generation with weak dependence on sample-specific inputs remains less developed, and existing models rarely make size-transferable generation a central design goal, leaving open whether a model trained on smaller cells preserves amorphous statistics at substantially larger sizes.

\textbf{Size Extrapolation.}\quad
Size extrapolation, where models trained on small inputs are evaluated on substantially larger ones, has been studied in graph learning, physical simulation, and sequence modeling~\citep{yehudai2021local,bevilacqua2021size,sanchez2020learning,press2022train}, with a common lesson that extrapolation typically requires architectural or representational biases that allow learned rules to be reused across input sizes. This remains underexplored for generative models of material structure.
A recent benchmark, RADII~\citep{radii}, evaluates size extrapolation for crystalline nanoparticles, but size extrapolation there is fundamentally trivial. The unit cell fully determines the infinite crystal, so a size-extrapolated ground truth is constructed by simply tiling it.
Amorphous materials lack any periodic unit to tile, and no single configuration is uniquely determined by a given composition (\cref{sec:preliminaries}). Size extrapolation is therefore a substantially harder and distinct problem here, one that remains unaddressed by prior work.

\section{Preliminaries}
\label{sec:preliminaries}

\textbf{Geometric Representation of Amorphous Materials.}\quad
We model an amorphous material as a geometric graph constructed from a finite atomic realization under periodic boundary conditions (PBC). Specifically, a realization containing $N$ atoms is denoted by
$\gM=(\mA,\mX,\mL)_N$, where $\mA=[a_i]_{i=1}^{N}$ contains the atomic numbers, $\mX=[\vx_i]_{i=1}^{N}\in\mathbb{R}^{3\times N}$ contains the Cartesian coordinates, and $\mL=[\vl_1,\vl_2,\vl_3]\in\mathbb{R}^{3\times3}$ specifies the finite cell matrix. Although amorphous materials lack intrinsic long-range periodicity, $\mL$ defines only the computational domain under PBC, rather than a crystallographic unit cell. Such finite periodic realizations are standard in melt-quench molecular dynamics and its machine-learning-accelerated variants~\citep{van1990force,deringer2017machine,deringer2018realistic}, including the simulations underlying the AINC and SiO$_x$ datasets used in this work~\citep{zheng2024ainc,erhard2024siox}. PBC suppress surface effects and enable a finite system to approximate the bulk material, while larger realizations reduce finite-size bias and capture structural statistics over longer length scales.

Each atom equivalently admits a fractional coordinate $\vf_i\in[0,1)^3$, such that $\vx_i=\mL\vf_i$. Under PBC, the relative geometry between atoms $i$ and $j$ is defined by the minimum-image displacement
\begin{equation}
    \vf_{ij}= (\vf_j-\vf_i)-\mathrm{round}(\vf_j-\vf_i),\qquad\vx_{ij}=\mL\vf_{ij}.
\end{equation}
All pairwise geometric quantities used throughout this work, including interatomic distances, relative directions, and neighborhood relations, are computed from $\vx_{ij}$.

Based on $\gM$, we construct a geometric graph
$\gG\coloneqq(\gV,\gE,\mL)$, where $\gV=\{1,\ldots,N\}$ is the set of atomic nodes and $\gE\subseteq\gV\times\gV$ specifies the atom pairs participating in local message passing. Each node $i\in\gV$ is associated with its Cartesian coordinate $\vx_i$ and a scalar feature $\vh_i$ initialized from the atomic number $a_i$. We denote the stacked node features by $\mH=[\vh_i]_{i\in\gV}$, while $\mL$ is retained as global geometric information for evaluating periodic interactions.

\textbf{Amorphous Structure Prediction.}\quad
Given the atomic composition $\mA$ of a realization with $N$ atoms, our goal is to predict its atomic coordinates $\mX$ and periodic cell $\mL$. Unlike crystal structure prediction, which typically searches for a discrete set of low-energy periodic structures, an amorphous composition corresponds to an ensemble of statistically valid realizations rather than a single deterministic structure. We therefore formulate amorphous structure prediction as learning the size-dependent conditional distribution
$p_N(\mX,\mL\mid\mA)$.

Beyond prediction at training sizes, we consider size extrapolation to $N^*\gg\max\gN_{\mathrm{train}}$, where $\gN_{\mathrm{train}}$ is the set of system sizes seen during training, and evaluate whether the model preserves local structural statistics and physical validity at these unseen scales.

\begin{figure*}[!t]
    \centering
    \input{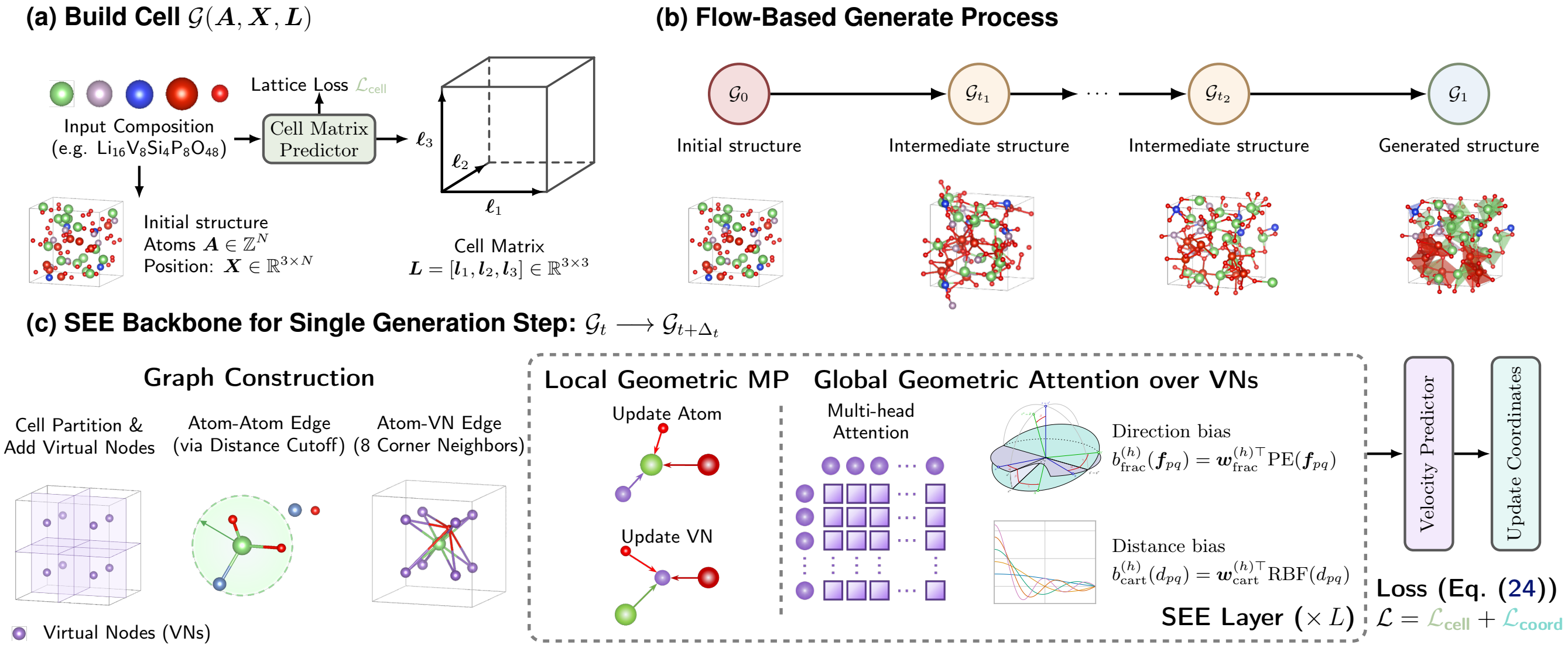}
    \caption{Overview of \Ours. (a) Given an input composition, a cell matrix predictor outputs the periodic cell $\hat{\mL}$ using an $N^{1/3}$-scaled prior and is supervised by the cell loss $\mathcal{L}_{\mathrm{cell}}$; the atomic coordinates are then initialized randomly within the predicted cell. (b) Conditioned on $\hat{\mL}$, a continuous flow transports the initial structure $\mathcal{G}_0$ through intermediate states to the predicted structure $\mathcal{G}_1$. (c) At each flow step, \OurNN alternates between local geometric message passing over atom--atom and atom--virtual edges and geometry-aware self-attention over virtual nodes. Distance and direction biases inject metric and periodic geometric information into the attention scores, and the resulting atomic features are mapped to coordinate velocities. The model is trained with the element-wise local OT coordinate loss $\mathcal{L}_{\mathrm{coord}}$ together with $\mathcal{L}_{\mathrm{cell}}$.}
    \label{fig:pipeline}
\end{figure*}

\textbf{Flow-Based Structure Prediction.}\quad
To model this conditional distribution, we adopt a flow-based generative framework~\citep{lipman2023flow} that continuously evolves an initial geometric graph into a target amorphous realization. As illustrated in~\cref{fig:pipeline}(b), starting from an initial graph $\gG_0$, the atomic identities and node count remain fixed, while the atomic coordinates, periodic cell, and geometric relations evolve over $t\in[0,1]$ according to a velocity field $\vu_\theta(\gG_t,t)$. For clarity, we express this evolution directly at the graph level as
\begin{equation}\label{eq:flow_matching}
    \gG_1=\gG_0+\int_0^1\vu_\theta(\gG_t,t)\,\mathrm{d}t.
\end{equation}
Defining a training path between the initial and target realizations requires an atom-wise correspondence between them. Since atoms of the same element are indistinguishable and admit no canonical ordering, this correspondence cannot be obtained by index-wise matching and must be constructed explicitly, as described in~\cref{ssec:local_ot}.

\section{Method}
\label{sec:method}

In this section, we present \Ours, a flow-based framework for amorphous structure prediction that supports size extrapolation. In~\cref{ssec:graph_init}, we describe how a geometric graph is initialized from a given atomic composition. In~\cref{ssec:ournn}, we introduce \OurNN, the backbone of \Ours, which predicts the coordinate velocity field along the flow trajectory. In~\cref{ssec:local_ot}, we present an element-wise local optimal transport strategy for establishing atom-wise correspondences between the initial and target realizations.
Finally, in~\cref{ssec:size_consistency}, we discuss the design rationale and limits of size extrapolation.

\subsection{Graph Initialization}
\label{ssec:graph_init}

\textbf{Cell Matrix Prediction.}\quad
As illustrated in~\cref{fig:pipeline}(a), given an atomic composition $\mA$, we directly predict the cell matrix $\hat{\mL}$ using a dedicated MLP $\sigma_{\mathrm{cell}}(\cdot)$:
\begin{equation}
    \hat{\mL}=N^{1/3}\sigma_{\mathrm{cell}}(\vc),
\end{equation}
where $\vc$ denotes the normalized composition vector obtained by dividing each elemental count in $\mA$ by the total atom count $N$. For example, \ce{Si16O24} with $N=40$ is represented as $\mathrm{Si}_{0.4}\mathrm{O}_{0.6}$. Consequently, compositions with the same stoichiometric ratio share an identical $\vc$, irrespective of system size. The explicit factor $N^{1/3}$ then separately encodes the physical prior that cell volume grows approximately linearly with atom count, allowing the predicted cell dimensions to scale naturally with system size.
We supervise the cell prediction using
\begin{equation}
    \gL_{\mathrm{cell}}=\|\hat{\mL}-\mL_{\mathrm{gt}}\|_F^2,
\end{equation}
which is combined with the flow-matching objective in the final training loss.

\textbf{Virtual Node Construction.}\quad
Based on the predicted cell $\hat{\mL}$, we partition the periodic domain into grids at an approximately fixed physical scale and place a virtual node at the center of each grid. Specifically, the number of partitions $n_d$ along the $d$-th cell vector is given by
\begin{equation}
    n_d = \max\!\left\{1,\operatorname{round}\!\left(\frac{\|\hat{\vl}_d\|}{r_g}\right)\right\}, \quad d\in\{1,2,3\},
\end{equation}
where $\hat{\mL}=[\hat{\vl}_1,\hat{\vl}_2,\hat{\vl}_3]$ and $r_g$ denotes the target grid scale, set to $5\,\text{\AA}$ in practice. The resulting virtual nodes form a regular spatial scaffold within the periodic cell, to which atoms are dynamically connected according to their current coordinates. Because both the predicted cell and the virtual-node scaffold are determined solely by the given composition, they remain fixed throughout the flow trajectory.

\textbf{Dynamic Edge Construction.}\quad
In contrast to the fixed scaffold, the atomic coordinates evolve continuously along the flow trajectory, and the coordinate-dependent edges change accordingly. At $t=0$, the initial fractional coordinates are sampled independently as $\vf_{i,0}\sim\mathcal{U}([0,1)^3)$ and transformed into Cartesian coordinates by $\vx_{i,0}=\hat{\mL}\vf_{i,0}$. During sampling, atom--atom edge indices are cached and rebuilt every 10 steps, while their relative geometric features and the atom--virtual connections and interpolation weights are evaluated from the current coordinates. The atom--atom edges $\gE_{AA}$ are built using the standard periodic multigraph cutoff construction~\citep{cgcnn}, with cutoff radius $r_c=8\,\text{\AA}$. For the atom--virtual edges $\gE_{AV}$, each atom is connected to the eight virtual nodes forming the corners of its enclosing parallelepiped, with the corresponding edge weights determined by trilinear interpolation.

\textbf{Atom-Virtual Edge Construction.}\quad
Let $\vf_i\in[0,1)^3$ denote the fractional coordinate of atom $i$, and let $\vn=(n_1,n_2,n_3)$ denote the grid resolution along each axis, with the virtual node at grid index $(u,v,w)\in\mathbb Z^3$ located at fractional coordinate $\vf_{uvw} = (\tfrac{u+1/2}{n_1},\tfrac{v+1/2}{n_2},\tfrac{w+1/2}{n_3})$.

We define the base grid index of atom $i$ as
\begin{equation}
    \mathrm{v\_idx}(i) = \left\lfloor \vf_i \odot \vn - \tfrac{1}{2} \right\rfloor,
\end{equation}
so that the $2^3=8$ neighboring grid indices of atom $i$ are given by $\{(\mathrm{v\_idx}(i) + \bm\delta) \mid \bm\delta \in \{0,1\}^3\}$. Each atom $i$ is connected to every virtual node in this set, forming the atom-virtual undirected edge set $\gE_{AV}$.

The trilinear interpolation weight assigned to edge $(i,uvw)$ is
\begin{equation}
    \label{eq:trilinear}
        w_{(i,uvw)}= \prod_{d=1}^{3} w_d(\delta_d), \,
        w_d(\delta_d)=
        \begin{cases}
            1-s_{i,d}, & \delta_d = 0,\\
            s_{i,d},   & \delta_d = 1,
        \end{cases}
\end{equation}
where $\delta_d = (u,v,w)_d - \mathrm{v\_idx}_d(i)$ is the index offset of virtual node $(u,v,w)$ relative to atom $i$, and $\vs_i=\{\vf_i\odot\vn-\tfrac12\}\in[0,1)^3$ denotes the fractional offset of atom $i$ within its enclosing grid cell, satisfying $\sum_{(u,v,w)}w_{(i,uvw)}=1$ by construction. We flatten the grid index $(u,v,w)$ into a single scalar index $p$ when referring to virtual nodes globally in the attention module (\cref{ssec:ournn}).

\subsection{\texorpdfstring{\OurNN}{SEE-Net}}
\label{ssec:ournn}

The flow-based framework is formulated in~\cref{eq:flow_matching}. We now describe how \OurNN parameterizes the velocity field $\vu_\theta$ from the evolving geometric graph, as illustrated in~\cref{fig:pipeline}(c).

\textbf{Node Feature Initialization.}\quad
At flow time $t$, we construct the initial feature of atom $i$ by integrating its atomic type, the current flow time, and an optional conditioning signal:
\begin{equation}
    \vh_i^{(0)}=\sigma_{\mathrm{init}}(\sigma_{\mathrm{atom}}(a_i),\sigma_t(t),\sigma_{\mathrm{cond}}(\ve)),
\end{equation}
where $\ve$ denotes an optional scalar condition, such as the energy per atom, and each $\sigma(\cdot)$ is implemented as an MLP. Each virtual node is initialized with a shared learnable type embedding.

\textbf{Local Geometric Message Passing.}\quad
We first exchange local geometric information by aggregating messages along the graph edges. For each edge $(i,j)\in\gE$, the message from node $j$ to node $i$ is computed as
\begin{equation}
    \vm_{ij}=\sigma_{\mathrm{msg}}(\vh_i,\vh_j,\bm\rho_{ij},\bm\alpha_{ij}),
\end{equation}
where $\bm\rho_{ij}=\mathrm{RBF}(\|\vx_{ij}\|)$ encodes the edge distance, while $\bm\alpha_{ij}$ describes its orientation relative to the mean local directions at the two endpoints. Inspired by directional message passing~\citep{dimenet,gasteiger2021gemnet}, we summarize incident edge directions at each node with a weighted mean vector to capture local directional information without explicitly enumerating triplets or constructing local coordinate frames.

For each node $i$, we compute a weighted mean orientation over all edges incident to it, treating its outgoing and incoming roles separately,
\begin{equation}
    \vr^{\mathrm{out}}_i =
    \frac{\sum_{e:i\to *} w_e \hat{\vr}_e}{\sum_{e:i\to *} w_e},\quad
    \vr^{\mathrm{in}}_j =
    \frac{\sum_{e:*\to j} w_e (-\hat{\vr}_e)}{\sum_{e:*\to j} w_e},
\end{equation}
where $e:i\rightarrow *$ denotes all edges with source $i$, $e:*\rightarrow j$ denotes all edges with target $j$, $\hat{\vr}_e$ is the unit direction of edge $e$, and $w_e$ is the edge weight defined in \cref{ssec:graph_init} (uniform for atom-atom edges, trilinear for atom-virtual edges). The vectors $\vr^{\mathrm{out}}_i$ and $\vr^{\mathrm{in}}_j$ are weighted first directional moments at nodes $i$ and $j$, respectively, against which individual edge directions are compared.

For an edge $e=(i,j)$, we form the angular feature from four scalar quantities: the dot product of the edge direction with each endpoint's weighted mean vector, and the norm of each mean vector,
\begin{equation}
\bm\alpha_{ij} =
\sigma_{\mathrm{ang}}(
\hat{\vr}_{ij}^\top\vr^{\mathrm{out}}_i,\,
\hat{\vr}_{ji}^\top\vr^{\mathrm{in}}_j,\,
\|\vr^{\mathrm{out}}_i\|,\,
\|\vr^{\mathrm{in}}_j\|
),
\end{equation}
where $\sigma_{\mathrm{ang}}$ is an MLP. The two dot-product terms measure the edge's alignment with the weighted mean vector at each endpoint. The two norm terms, $\|\vr^{\mathrm{out}}_i\|,\|\vr^{\mathrm{in}}_j\|\in[0,1]$, quantify the weighted directional imbalance of the incident edges, approaching zero when their directions balance and one when they align in the same direction. Together, these features provide a compact description of first-order directional structure without explicitly enumerating triplets. All four quantities are computed directly from Cartesian edge directions expressed in the canonical frame fixed by the predicted cell (\cref{ssec:graph_init}).

For an atom node $i$, the atom-atom and atom-virtual messages are aggregated as
\begin{equation}
    \begin{aligned}
        \vm_{i,AA} &=
        \frac{1}{\lvert\gN_{\text{atom}}(i)\rvert}
        \sum_{j \in \gN_{\text{atom}}(i)} \vm_{ij},\\
        \vm_{i,AV} &=
        \frac{\sum_{j \in \gN_{\text{virtual}}(i)} w_{ij}\vm_{ij}}
             {\sum_{j \in \gN_{\text{virtual}}(i)} w_{ij}},
    \end{aligned}
\end{equation}
where $\gN_{\text{atom}}(i)$ and $\gN_{\text{virtual}}(i)$ are the set of atom and virtual neighbor nodes of $i$, respectively. Since $w_e=1$ for all $e\in\gE_{AA}$, $\vm_{i,AA}$ reduces to an unweighted mean over local atomic neighbors, whereas $\vm_{i,AV}$ is weighted by the trilinear coefficients in \cref{eq:trilinear}, so that virtual nodes closer to atom $i$ contribute more strongly.

We combine the two atomic components as
\begin{equation}
    \vm_i=\lambda_{AA}\vm_{i,AA}+\lambda_{AV}\vm_{i,AV},
\end{equation}
where $\lambda_{AA}$ and $\lambda_{AV}$ are learnable scalars.

For a virtual node $p$, the aggregated message is a single trilinear-weighted mean over its incident atoms,
\begin{equation}
    \vm_p = \frac{\sum_{i \in \gN_p} w_{(i,p)}\,\vm_{pi}}{\sum_{i \in \gN_p} w_{(i,p)}},
\end{equation}
using the same weights $w_{(i,p)}$ as \cref{eq:trilinear} by symmetry of the undirected edge $(i,p)\in\gE_{AV}$, with no analogous same-type term to mix in, since virtual-node-to-virtual-node exchange is handled by the global attention described below.

We then update the two node types through residual connections:
\begin{equation}
    \begin{aligned}
        \vh_i' &= \vh_i + \sigma_{\mathrm{node}}(\vh_i,\vm_i),\\
        \vh_p' &= \vh_p + \sigma_{\mathrm{node}}(\vh_p,\vm_p).
    \end{aligned}
\end{equation}
Through this operation, atoms exchange local geometric information with the surrounding virtual-node scaffold.

\textbf{Global Geometric Attention over Virtual Nodes.}\quad
To capture dependencies beyond local neighborhoods, we treat the virtual nodes as regional tokens and perform self-attention over them. This design allows information to travel across distant regions of the periodic cell without requiring dense atom--atom connectivity. From each locally updated feature $\vh_p'$, we obtain the query, key, and value representations as $\vq_p=\mW_Q\vh_p'$, $\vk_p=\mW_K\vh_p'$, and $\vv_p=\mW_V\vh_p'$.

To make these global interactions aware of the periodic geometry, we introduce a positional encoding tailored to fractional displacements. Specifically, for any fractional displacement $\vz=(z_1,z_2,z_3)$, we define
\begin{equation}
    \mathrm{PE}(\vz)=\bigoplus_{d=1}^{3}\bigoplus_{k=1}^{K}[\sin(2\pi k z_d),\cos(2\pi k z_d)]\in\sR^{6K},
\end{equation}
where $\bigoplus$ denotes concatenation. By using integer harmonics, the encoding satisfies $\mathrm{PE}(\vz+\vn)=\mathrm{PE}(\vz)$ for any $\vn\in\mathbb{Z}^3$ and therefore assigns identical representations to fractional displacements that are equivalent under PBC.

For each pair of virtual nodes $p$ and $q$, we compute the PBC-wrapped fractional displacement $\vf_{pq}$ and its Cartesian counterpart $\vx_{pq}=\hat{\mL}\vf_{pq}$. Their relative geometry is incorporated into the attention score through complementary fractional and Cartesian biases:
\begin{equation}
    \ell_{pq}=\frac{\vq_p^\top\vk_q}{\sqrt{d_h}}+b_{\mathrm{frac}}(\vf_{pq})+b_{\mathrm{cart}}(\|\vx_{pq}\|).
\end{equation}
The fractional and Cartesian biases are defined as
\begin{align}
    b_{\mathrm{frac}}(\vf_{pq})
        &=\vw_{\mathrm{frac}}^\top\mathrm{PE}(\vf_{pq}),\\
    b_{\mathrm{cart}}(\|\vx_{pq}\|)
        &=\vw_{\mathrm{cart}}^\top\mathrm{RBF}(\|\vx_{pq}\|).
\end{align}
The fractional bias describes the signed relative displacement on the periodic grid, whereas the Cartesian bias encodes the corresponding physical distance under the predicted cell. Together, these terms allow the attention weights to account for both periodic geometry and metric separation.

Using the resulting geometry-aware attention weights, we update the virtual-node features with a residual connection and layer normalization:
\begin{equation}
    \vh_p''=\mathrm{LN}\!\left(\vh_p'+\mW_O\sum_q\mathrm{softmax}_q(\ell_{pq})\vv_q\right).
\end{equation}
In practice, this operation is performed across multiple attention heads, whose outputs are combined through the output projection. Although attention itself is confined to the virtual nodes, the context it gathers is passed back to the atoms through atom--virtual message passing in the following layer. Repeated exchange between the two node types therefore allows the atomic representations to progressively incorporate information from distant spatial regions.
Overall, each SEE-Net layer costs $O(Nm)$ for local message passing, where $m$ is the average node degree bounded by the fixed cutoffs $r_c,r_g$ and independent of $N$, plus $O(N_{\text{virtual}}^2)$ for virtual-node attention. Since virtual nodes are placed on a coarser grid ($r_g=5\,\text{\AA}$) than typical interatomic spacing, $N_{\text{virtual}}\ll N$ in practice, making the attention cost substantially smaller than dense attention over all atoms.

\textbf{Velocity Prediction and Coordinate Update.}\quad
After $L$ alternating layers of local message passing and global virtual-node attention, we use a velocity prediction head to map the final atomic representations to coordinate velocities in Cartesian space. For each atom $i$, the predicted velocity is
\begin{equation}
    \hat{\vu}_i^{\mathrm{cart}}(t)=\mW_{\mathrm{out}}\mathrm{LN}(\vh_i^{(L)}).
\end{equation}
Collecting the velocities of all atoms as $\hat{\mU}_t=[\hat{\vu}_i^{\mathrm{cart}}(t)]_{i=1}^{N}$, we advance the coordinates over a flow step of size $\Delta t$ according to
\begin{equation}
    \mX_{t+\Delta t}=\mX_t+\Delta t\,\hat{\mU}_t.
\end{equation}
The updated coordinates determine relative geometry and atom--virtual interpolation at the next step, with atom--atom indices following the rebuild schedule above; the predicted cell and virtual-node scaffold remain fixed.

\subsection{Training with Element-wise Local OT}
\label{ssec:local_ot}

\begin{figure}[htbp]
    \centering
    \includegraphics[width=\linewidth]{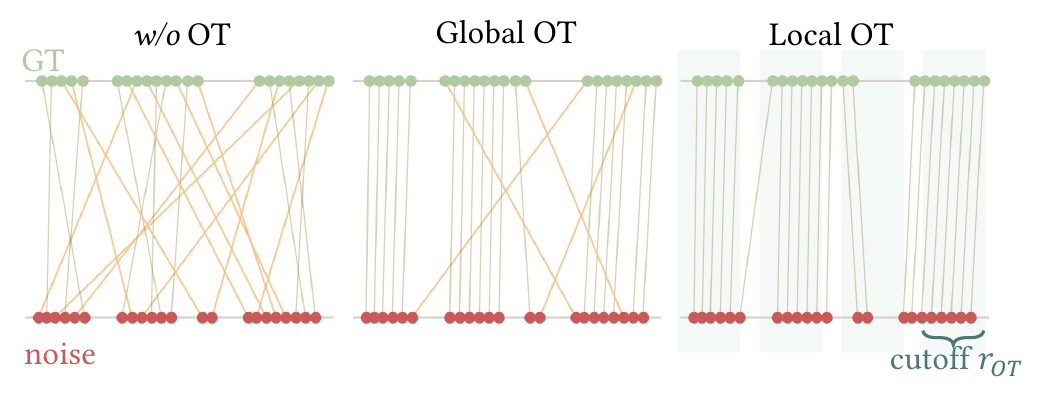}
    \caption{
    Comparison of coupling strategies between initial points (bottom) and ground-truth atoms (top) for the same one-dimensional periodic configuration.
    Without OT (\emph{left}), arbitrary ordering produces frequent trajectory crossings.
    Global OT (\emph{middle}) minimizes the total displacement but may retain a few long-range matches.
    Local OT (\emph{right}) favors matches within a neighborhood of radius $r_{\mathrm{OT}}$ (shaded bands), substantially reducing long-range displacements.
    }
    \label{fig:ot}
\end{figure}

We stabilize flow-matching training for size-extrapolative amorphous structure prediction by using element-wise optimal transport to determine the order of same-element atoms in the initial point cloud, as illustrated in~\cref{fig:ot}. This order constrains the expected displacement of each atom as the generated system size increases.

\textbf{Ordering Initial Point Clouds.}\quad
Atoms of the same element are indistinguishable and therefore have no canonical order in a point-cloud representation. Multiple orderings thus represent the same structure, while an arbitrary ordering may produce long and crossing trajectories, particularly in large systems (\cref{fig:ot}, \emph{left}). These large displacements make the velocity-regression task more difficult and can destabilize flow-matching training~\citep{tong2024improving}. Following~\citet{song2023equivariant}, we determine the ordering by solving an element-wise OT problem between the initial points and target atoms.

\textbf{Local Matching.}\quad
Global OT minimizes the total displacement but does not directly control the largest individual match. As shown in~\cref{fig:ot} (\emph{middle}), it removes most crossings but may still produce a few long-range pairs, whose maximum displacement can grow with system size. Because these displacements may exceed the fixed receptive field of the network, we introduce a locality-aware OT objective that favors matching within a cutoff radius (\cref{fig:ot}, \emph{right}).

A strict cutoff may make the assignment infeasible when an initial point or target atom has no nearby same-element candidate. We therefore mark an initial--target pair as a candidate if at least one of the following conditions holds: (i) \textbf{Cutoff neighborhood:} their minimum-image Cartesian distance under periodic boundary conditions is smaller than $r_{\mathrm{OT}}$; (ii) \textbf{Initial-to-target neighborhood:} the target atom is among the $k$ nearest target atoms to the initial point; (iii) \textbf{Target-to-initial neighborhood:} the initial point is among the $k$ nearest initial points to the target atom.

The cutoff rule favors local matches, while the bidirectional top-$k$ rules ensure that every initial point and target atom has at least one candidate. We use a preferred matching radius $r_{\mathrm{OT}}=6\,\text{\AA}$, fallback $k=8$, and penalty $\Gamma=10^4$. The OT radius and atom cutoff $r_c=8\,\text{\AA}$ are separate physical scales; their sensitivity is evaluated in~\cref{ssec:cutoff_sensitivity}.

\textbf{Mathematical Formulation.}\quad
For each element $a$, we solve the penalized Hungarian problem
\begin{equation}\label{eq:hungarian_ot}
    \pi_a^\star
    =\arg\min_{\pi_a\in S_{\mathcal I_a}}
    \sum_{i\in\mathcal I_a}[d^2_{i,\pi_a(i)}+\Gamma(1-A^a_{i,\pi_a(i)})],
\end{equation}
where $d_{ij}$ is the minimum-image Cartesian distance between initial point $i$ and target atom $j$, $A^a_{ij}\in\{0,1\}$ indicates whether $(i,j)$ satisfies the candidate rule, and $\Gamma$ is a large finite penalty for non-candidate pairs. Because non-candidate pairs are penalized rather than excluded, the problem remains feasible even when no fully local perfect matching exists. \Cref{fig:ot} illustrates the intended effect; the structural consequences of the training variants and radius choices are assessed in~\cref{ssec:ablation,ssec:cutoff_sensitivity}.

\textbf{Training Objective.}\quad
After solving~\cref{eq:hungarian_ot} independently for each element $a$, each initial point $i\in\mathcal I_a$ is matched to a ground-truth site $\pi_a^\star(i)$. The model is then trained end-to-end with
\begin{equation}\label{eq:loss_total}
    \gL
    =
    \gL_{\mathrm{cell}}
    +
    \gL_{\mathrm{coord}},
\end{equation}
where the coordinate loss is
\begin{equation}
    \gL_{\mathrm{coord}}
    =
    \frac{1}{N}
    \sum_{i=1}^{N}\|\hat{\vu}_{\theta,i}^{\mathrm{cart}}-\vu_i^{\star,\mathrm{cart}}\|^2.
\end{equation}
Here, $\vu_i^{\star,\mathrm{cart}}$ denotes the Cartesian velocity target induced by the element-wise Local OT ordering.

\subsection{\texorpdfstring{Design for Size Extrapolation}{Design for Size Extrapolation}}
\label{ssec:size_consistency}

\begin{figure}[htbp]
    \centering
    \includegraphics[width=\linewidth]{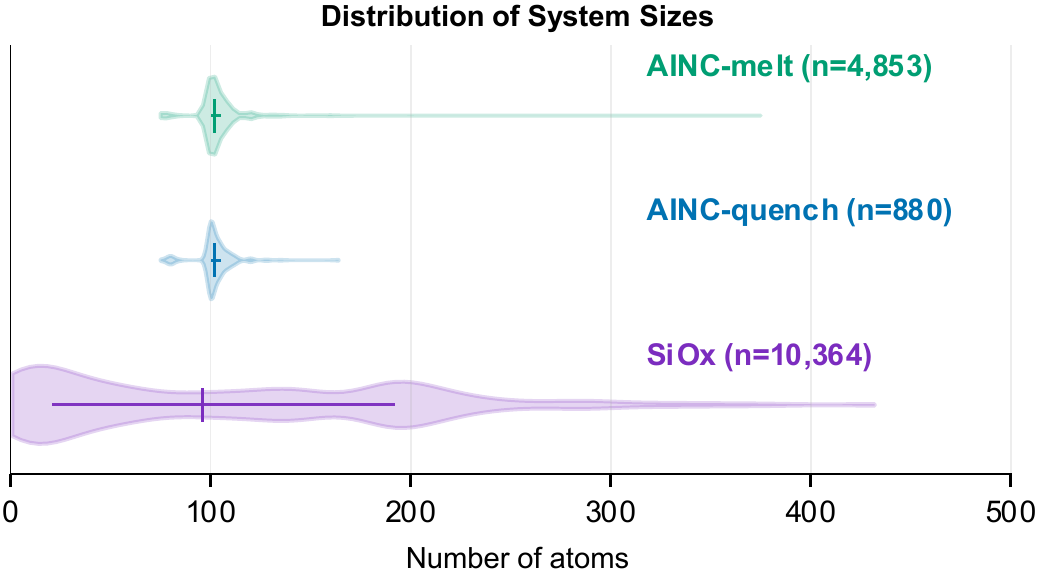}
    \caption{Distribution of system sizes (number of atoms per structure) across the three datasets used in our experiments.}
    \label{fig:dataset_count}
\end{figure}

Size extrapolation requires maintaining an appropriate physical scale as the number of atoms increases. As shown in~\cref{fig:dataset_count}, AINC structures are concentrated around approximately 100 atoms, whereas our evaluation extends to more than 2,000 atoms. SEE addresses this change in scale through complementary choices in cell prediction, local computation, and training correspondence.

First, the cell predictor separates composition from system size through $\hat{\mL}=N^{1/3}\sigma_{\mathrm{cell}}(\vc)$. For a fixed normalized composition $\vc$, the predicted cell volume is proportional to $N$, preserving the predicted atomic number density as the system grows. This explicit scaling avoids requiring the network to infer the volume--size relation from small-system training examples. Second, the atom cutoff $r_c=8\,\text{\AA}$ and virtual-grid spacing $r_g=5\,\text{\AA}$ keep local interactions at approximately fixed physical scales. Shared message-passing parameters can therefore act on comparable local neighborhoods in systems of different sizes, while global attention among virtual nodes enables communication across spatially separated regions. Its geometric biases make this communication sensitive to physical distance and periodic geometry.

Third, local OT favors training correspondences within a preferred radius of $r_{\mathrm{OT}}=6\,\text{\AA}$, discouraging long-distance matches while retaining feasibility through nearest-neighbor candidates and a finite penalty. This complements the fixed-scale local architecture without imposing a strict displacement bound. The ablation results in~\cref{tab:ablations} illustrate the importance of explicitly accounting for system size: removing the $N^{1/3}$ cell scaling slightly improves in-domain RDF distance (0.0254 versus 0.0278), but increases the error at 2,000 atoms to 0.5424, compared with 0.0288 for SEE. Together, these design choices provide a basis for transferring learned structural rules across sizes; their effectiveness is assessed empirically over the evaluated range rather than guaranteed for arbitrary system sizes.

\section{Experiments}
\label{sec:experiments}

We first introduce the structural evaluation metrics (\cref{ssec:metrics}). We then evaluate geometric structural fidelity and single-point energy and force distributions on AINC (\cref{ssec:ainc}), followed by energy-conditioned generation on SiO$_x$ (\cref{ssec:siox}). Finally, we assess computational efficiency and scaling (\cref{ssec:efficiency}), examine cutoff sensitivity (\cref{ssec:cutoff_sensitivity}), and analyze model components through ablation studies (\cref{ssec:ablation}).

\subsection{Evaluation Metrics}
\label{ssec:metrics}

For a given composition, an amorphous material may admit multiple structurally distinct yet physically plausible realizations, making one-to-one comparison with a single reference structure inappropriate. We therefore evaluate predicted structures at the ensemble level by comparing physically meaningful structural distributions computed under periodic boundary conditions. Specifically, we report three complementary Wasserstein distances that characterize global pair correlations, local coordination environments, and, where applicable, cation--anion organization. Lower values indicate closer agreement with the reference ensemble.

\textbf{RDF Dist.}\quad
To characterize global pairwise structure, we compute the total radial distribution function $g(r)$ over all atom pairs. After discretizing $g(r)$ into a vector $\vg$, we define
\begin{equation}
    D_{\mathrm{RDF}}=W(\vg_{\mathrm{pred}},\vg_{\mathrm{ref}}),
\end{equation}
where $W(\cdot,\cdot)$ denotes the Wasserstein distance.
For each structure, the total RDF is computed without resolving atom types, since element-specific local chemistry is evaluated separately by FCS Dist and Cat--An Dist. We use $B$ radial bins up to a cutoff $r_{\max}$. Because RDF values beyond half the shortest cell dimension are distorted by periodic images, we choose the largest valid radius for the reference structure and truncate both generated and reference RDFs to this common range.

\textbf{FCS Dist.}\quad
To characterize local coordination environments, we consider the first coordination shell around backbone-center atoms, such as P and Si. We classify high-electronegativity atoms ($\chi>2.5$) as anions, metallic elements as cations, and the remaining non-metal elements as backbone centers. For each backbone element $a$, we count neighboring anions within a covalent cutoff $(r_a+r_{\mathrm{an}})\alpha$, where $r_a$ and $r_{\mathrm{an}}$ are the corresponding covalent radii and $\alpha=1.3$. These counts yield an element-wise coordination-number distribution for each ensemble. Let $\mathcal{A}_{\mathrm{center}}$ denote the set of backbone-center element types and $\vp^a$ the coordination-number distribution associated with element $a$. We define
\begin{equation}
    D_{\mathrm{FCS}}=\frac{1}{\lvert\mathcal{A}_{\mathrm{center}}\rvert}\sum_{a\in\mathcal{A}_{\mathrm{center}}}W(\vp^a_{\mathrm{pred}},\vp^a_{\mathrm{ref}}).
\end{equation}
Averaging over element types rather than individual atoms prevents abundant species from dominating the metric and gives equal importance to structurally relevant minority elements.
Elements absent from either ensemble are skipped in the average over $\mathcal{A}_{\mathrm{center}}$.

\textbf{Cat--An Dist.}\quad
To examine the local environment of mobile species, we compute each cation's distance to its nearest anion and denote the resulting distribution by $\vq$. Using the atom-role classification above, we compute these distances under PBC and pool them across all cations into a single ensemble-level distribution, so that more abundant cation species contribute proportionally more samples. Unlike FCS Dist, which weights backbone elements equally, Cat--An Dist measures the pooled physical length scale of cation--anion interactions. This distribution characterizes local cation--anion organization and provides a structural proxy for cation mobility in solid-state electrolytes. We define
\begin{equation}
    D_{\mathrm{Cat\text{-}An}}=W(\vq_{\mathrm{pred}},\vq_{\mathrm{ref}}).
\end{equation}

\subsection{Experiments on the AINC Dataset}
\label{ssec:ainc}

\begin{figure*}[tp]
    \centering
    \includegraphics[width=\linewidth]{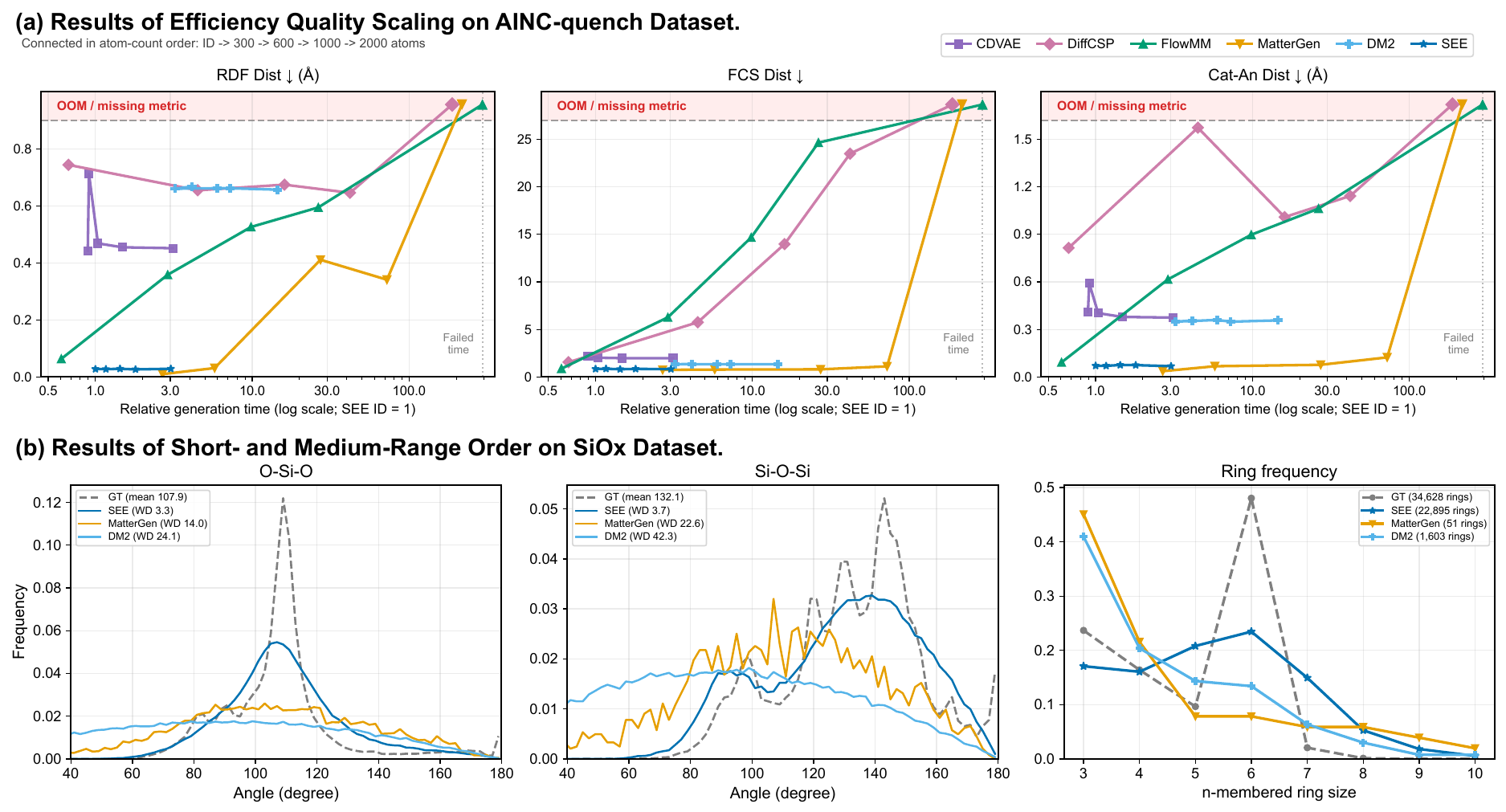}
    \caption{Efficiency--quality scaling and structural fidelity of our \Ours compared with the baselines. (a) Efficiency--quality trade-off on AINC-quench across the in-domain setting (ID) and target sizes of 300, 600, 1,000, and 2,000 atoms. Structural fidelity is measured by RDF Dist, FCS Dist, and Cat--An Dist, while efficiency is measured by relative inference time on a logarithmic scale, normalized to the in-domain runtime of \Ours. Our \Ours maintains low structural error and inference cost as the system size increases, whereas the baselines either lose fidelity or fail because of out-of-memory errors or timeouts. (b) Local and medium-range structural fidelity on SiO$_x$. The left and middle panels compare the O--Si--O and Si--O--Si bond-angle distributions with the references and report the corresponding Wasserstein distances (WD). The right panel compares ring-size distributions. Our \Ours most closely reproduces the reference bond-angle and ring statistics, including the total ring count, for which the baselines deviate by more than an order of magnitude.}
    \label{fig:dataset_results}
\end{figure*}

\begin{table*}[!t]
\centering
\caption{Results on AINC-melt and AINC-quench across system sizes. Lower values indicate better performance for all three metrics. Bold indicates the best performance, while underlining indicates the second-best. Asterisks mark memory-oriented, inference-only MatterGen runs; standardized unmodified profiles are reported in~\cref{tab:runtime_memory}.}
\label{tab:AINC_main}
\small
\setlength{\tabcolsep}{4pt}
\renewcommand{\arraystretch}{1.05}
\begin{adjustbox}{max width=\textwidth}
\begin{tabular}{l*{5}{c}@{\hspace{12pt}}*{5}{c}}
\toprule
\multirow{3}{*}{Model} & \multicolumn{5}{c}{AINC-melt} & \multicolumn{5}{c}{AINC-quench} \\
\cmidrule(lr){2-6}\cmidrule(lr){7-11}
 & \multicolumn{5}{c}{Number of atoms} & \multicolumn{5}{c}{Number of atoms} \\
 & In domain & 300 & 600 & 1,000 & 2,000 & In domain & 300 & 600 & 1,000 & 2,000 \\
\midrule
\multicolumn{11}{c}{RDF Dist $\downarrow$} \\
\midrule
    Random & 0.6545 & 0.6532 & 0.6518 & 0.6521 & 0.6527 & 0.6587 & 0.6494 & 0.6504 & 0.6496 & 0.6492 \\
    CDVAE~\citep{cdvae} & 0.3076 & 0.2788 & 0.2725 & 0.2731 & \underline{0.2783} & 0.4427 & 0.7122 & 0.4683 & 0.4546 & \underline{0.4513} \\
    DiffCSP~\citep{diffcsp} & 0.2661 & 0.4946 & 0.3742 & 0.4342 & OOM & 0.7435 & 0.6544 & 0.6740 & 0.6455 & OOM \\
    FlowMM~\citep{flowmm} & 0.0284 & 0.2871 & 0.4813 & 0.5719 & OOM & 0.0636 & 0.3584 & 0.5258 & 0.5943 & OOM \\
    MatterGen~\citep{mattergen} & \underline{0.0102} & \underline{0.0100} & \textbf{0.0094}* & \underline{0.0114}* & OOM & \textbf{0.0100} & \underline{0.0313} & \underline{0.4108}* & \underline{0.3409}* & OOM \\
    DM2~\citep{dm2} & 0.6533 & 0.6553 & 0.6542 & 0.6580 & OOM & 0.6677 & 0.6599 & 0.6617 & 0.6613 & 0.6566 \\
    \textbf{\Ours (Ours)} & \textbf{0.0092} & \textbf{0.0077} & \underline{0.0098} & \textbf{0.0078} & \textbf{0.0085} & \underline{0.0278} & \textbf{0.0275} & \textbf{0.0288} & \textbf{0.0266} & \textbf{0.0288} \\
\midrule
\multicolumn{11}{c}{FCS Dist $\downarrow$} \\
\midrule
    Random & 0.6127 & 0.6167 & 0.6175 & 0.6243 & 0.6027 & 1.2768 & 1.2934 & 1.2491 & 1.2711 & 1.3104 \\
    CDVAE~\citep{cdvae} & 0.7921 & 0.7966 & 0.7881 & 0.8297 & \underline{0.7944} & 2.1587 & 2.2115 & 2.0221 & 1.9765 & 1.9802 \\
    DiffCSP~\citep{diffcsp} & 0.5928 & 0.7155 & 1.0760 & 1.6064 & OOM & 1.5565 & 5.7536 & 13.9743 & 23.4795 & OOM \\
    FlowMM~\citep{flowmm} & 0.2797 & 2.3279 & 5.8958 & 10.5556 & OOM & 0.8770 & 6.2696 & 14.6697 & 24.6398 & OOM \\
    MatterGen~\citep{mattergen} & \textbf{0.2002} & \textbf{0.2396} & \underline{0.2717}* & \underline{0.3188}* & OOM & \textbf{0.7460} & \textbf{0.7822} & \textbf{0.8047}* & \underline{1.1159}* & OOM \\
    DM2~\citep{dm2} & 1.4422 & 1.5671 & 1.5245 & 1.5382 & OOM & 1.3546 & 1.3472 & 1.3434 & 1.3512 & \underline{1.3362} \\
    \textbf{\Ours (Ours)} & \underline{0.2689} & \underline{0.2445} & \textbf{0.2455} & \textbf{0.2472} & \textbf{0.2459} & \underline{0.8478} & \underline{0.8641} & \underline{0.8154} & \textbf{0.8510} & \textbf{0.8280} \\
\midrule
\multicolumn{11}{c}{Cat--An Dist $\downarrow$} \\
\midrule
    Random & 0.2534 & 0.2654 & 0.2919 & 0.2982 & 0.2892 & 0.3693 & 0.3619 & 0.3626 & 0.3606 & 0.3586 \\
    CDVAE~\citep{cdvae} & 0.1449 & 0.1423 & 0.1581 & 0.1379 & \underline{0.1421} & 0.4106 & 0.5918 & 0.4028 & 0.3788 & 0.3748 \\
    DiffCSP~\citep{diffcsp} & 0.2085 & 28.4709 & 60.6321 & 66.8463 & OOM & 0.8145 & 1.5728 & 1.0088 & 1.1421 & OOM \\
    FlowMM~\citep{flowmm} & 0.0369 & 0.7317 & 1.0922 & 1.3181 & OOM & 0.0925 & 0.6159 & 0.8973 & 1.0623 & OOM \\
    MatterGen~\citep{mattergen} & \underline{0.0318} & \underline{0.0724} & \textbf{0.0578}* & \underline{0.0723}* & OOM & \textbf{0.0367} & \textbf{0.0678} & \underline{0.0769}* & \underline{0.1237}* & OOM \\
    DM2~\citep{dm2} & 0.8767 & 1.3414 & 1.5789 & 1.9717 & OOM & 0.3560 & 0.3491 & 0.3599 & 0.3489 & \underline{0.3572} \\
    \textbf{\Ours (Ours)} & \textbf{0.0306} & \textbf{0.0620} & \underline{0.0678} & \textbf{0.0657} & \textbf{0.0613} & \underline{0.0709} & \underline{0.0705} & \textbf{0.0755} & \textbf{0.0748} & \textbf{0.0682} \\
\bottomrule
\end{tabular}
\end{adjustbox}
\end{table*}

\textbf{Experiment Setup.}\quad
We evaluate on two subsets of AINC~\citep{zheng2024ainc}, an \textit{ab initio} non-crystalline structure dataset developed for studying ionic diffusivity in candidate solid-state electrolytes. The full collection covers 4,849 compositions spanning 79 elements, most of which contain lithium. After removing invalid samples during preprocessing, AINC-melt contains 4,853 structures obtained by melting compounds at $5,000\,\mathrm{K}$ with MPMorph. We randomly split them into 3,397/970/486 training/validation/test structures, following an approximate $7{:}2{:}1$ ratio. AINC-quench is constructed from 220 parent compounds selected from AINC-melt. For each compound, the final frame at $5,000\,\mathrm{K}$ is instantaneously quenched with MPMorph to $1,000$, $1,500$, $2,000$, and $2,500\,\mathrm{K}$, yielding 880 structures in total. To prevent leakage among structures derived from the same compound, we split AINC-quench at the parent-compound level, assigning 180/20/20 compounds to the training/validation/test sets and obtaining 720/80/80 structures, respectively. The two subsets are modeled independently, with a separate model trained and evaluated on each subset using its respective split rather than through pretraining and finetuning.

For each subset, we evaluate in-domain prediction and nominal target sizes of 300, 600, 1,000, and 2,000 atoms, using the method-specific composition and cell handling described in~\cref{app:experiment_details}. We compare our \Ours with CDVAE~\citep{cdvae}, DiffCSP~\citep{diffcsp}, FlowMM~\citep{flowmm}, MatterGen~\citep{mattergen}, and DM2~\citep{dm2} in terms of RDF Dist, FCS Dist, and Cat--An Dist. We also include a random-placement baseline that samples atomic coordinates uniformly within the reference cell, thereby preserving the composition and periodic cell without introducing learned structural correlations.

All three structural metrics compare generations with the original composition-associated small-cell AINC test ensembles, rather than independently simulated size-matched references. We request one realization per condition and scale.

\textbf{Results.}\quad
Meaningful size extrapolation requires structural fidelity and computational cost to remain well controlled as the system grows. We therefore evaluate prediction quality together with inference efficiency and completion behavior.

\Cref{tab:AINC_main} reports RDF, FCS, and Cat--An distances on both AINC subsets across all evaluated sizes, complementing the AINC-quench curves in~\cref{fig:dataset_results}(a). MatterGen is competitive at smaller sizes, although on AINC-quench its RDF error is already substantially larger at 600 atoms. At 1,000 atoms, SEE has lower errors than MatterGen on all three metrics for both subsets. Asterisks identify memory-oriented, inference-only MatterGen modifications; they do not indicate retraining. Absolute common-hardware runtime and memory profiles, including incomplete cases, are reported separately in~\cref{ssec:efficiency}. CDVAE, DiffCSP, FlowMM, and DM2 have substantially poorer structural fidelity than SEE across most evaluated settings.

An approximately flat error curve does not, by itself, demonstrate successful size transfer: a method may remain stable simply because its predictions are consistently uninformative. The random-placement baseline makes this distinction explicit. Although CDVAE and DM2 exhibit relatively little variation across system sizes, their structural fidelity remains well below that of \Ours and MatterGen. In particular, the RDF Dist of DM2 is comparable to random placement on both AINC subsets, indicating that it captures little pair-correlation structure beyond chance. DiffCSP and FlowMM instead deteriorate markedly as the system size increases and, in several settings, perform worse than random placement. This pattern is consistent with the growing difficulty of unrestricted matching or coupling procedures, for which long-range correspondence errors may accumulate in larger systems. By contrast, our \Ours remains substantially better than random placement throughout the full size range, indicating that its size-stable behavior reflects learned structural features rather than uniformly uninformative predictions.

\textbf{More Results on Energy and Force Evaluation.}\quad
To complement the geometric evaluation, we compute single-point energies and forces for SEE, MatterGen, and DM2 using frozen MatterSim-v1.0.0-5M~\citep{mattersim} under three-dimensional PBC, without relaxation or use of this potential in training, selection, or generation. Energy WD and Force WD compare the distributions of energy per atom $E/N$ and mean atomic force magnitude $N^{-1}\sum_i\|\mathbf F_i\|$, respectively, with the corresponding small-cell AINC reference distributions, weighting each structure equally.

\begin{table*}[!t]
\centering
\caption{Single-point energy and mean-force distribution distances to the corresponding AINC references, evaluated with frozen MatterSim-5M. For results marked with $*$, some structures produce divergent energy or force values; metrics are computed using only numerically meaningful (finite) outputs. Evaluation coverage is reported in~\cref{app:validation_details}. $\dagger$ marks MatterGen outputs generated with inference-only graph-construction adaptations at 600 and 1,000 atoms, details are shown in~\cref{app:validation_details}.}
\label{tab:mattersim}
\small
\setlength{\tabcolsep}{4pt}
\begin{adjustbox}{max width=\textwidth}
\begin{tabular}{ll*{8}{c}}
\toprule
\multirow{2}{*}{Dataset} & \multirow{2}{*}{Model} & \multicolumn{4}{c}{Energy WD (eV/atom) $\downarrow$} & \multicolumn{4}{c}{Force WD (eV/\AA) $\downarrow$} \\
\cmidrule(lr){3-6}\cmidrule(lr){7-10}
 & & In domain & 300 & 600 & 1,000 & In domain & 300 & 600 & 1,000 \\
\midrule
\multirow{3}{*}{AINC-melt}
& DM2~\citep{dm2} & 16.8109$^{*}$ & 17.5935$^{*}$ & 17.7510$^{*}$ & 18.2020$^{*}$ & 108.6767$^{*}$ & 113.5974$^{*}$ & 113.6234$^{*}$ & 115.1303$^{*}$ \\
& MatterGen~\citep{mattergen} & 0.0757 & 0.1418 & 0.2238$^{\dagger}$ & 0.2869$^{\dagger}$ & 0.3532 & 0.3257 & 0.5835$^{\dagger}$ & 0.7756$^{\dagger}$ \\
& \textbf{\Ours (Ours)} & 0.1310 & 0.1484 & 0.1581 & 0.1501 & 0.2510 & 0.3886 & 0.3739 & 0.3135 \\
\midrule
\multirow{3}{*}{AINC-quench}
& DM2~\citep{dm2} & 19.1622 & 20.1124 & 19.0161 & 19.8034 & 133.3576 & 140.9193 & 136.3626 & 143.3821 \\
& MatterGen~\citep{mattergen} & 0.2796 & 0.5656 & 0.8423$^{\dagger}$ & 1.1822$^{\dagger}$ & 0.6866 & 1.4148 & 2.8296$^{\dagger}$ & 4.3826$^{\dagger}$ \\
& \textbf{\Ours (Ours)} & 0.9338 & 1.1801 & 0.9943 & 1.0171 & 3.2560 & 4.8897 & 4.0744 & 4.0680 \\
\bottomrule
\end{tabular}
\end{adjustbox}
\end{table*}

\Cref{tab:mattersim} shows that SEE and MatterGen are competitive on AINC-melt at ID and 300 atoms, while SEE has lower energy and force distances at 600 and 1,000 atoms. DM2 deviates much more strongly even among finite outputs. On AINC-quench, MatterGen is better at the smaller scales, whereas SEE has lower energy and force distances at 1,000 atoms.

Additional structure-factor analysis shows increasing consistency between adjacent generation sizes over a shared wavevector range, while larger cells provide access to longer wavelengths; details are given in~\cref{app:reciprocal_details}.

\subsection{Experiments on the \texorpdfstring{SiO$_x$}{SiOx} Dataset}
\label{ssec:siox}

\begin{table}[!t]
\centering
\caption{Results on $\text{SiO}_{x}$ dataset. Bold indicates the best performance, while underlined indicates the second-best.}
\label{tab:siox}
\setlength{\tabcolsep}{7pt}
\begin{adjustbox}{max width=\linewidth}
\begin{tabular}{lcccc}
\toprule
    Models      & Pred Val $\uparrow$ & Struc Val $\uparrow$ & RDF Dist $\downarrow$ & FCS Dist $\downarrow$ \\
    \midrule
    DM2~\citep{dm2} & \textbf{100.00\%} &  35.77\%   & 0.2290 & 1.7284 \\
    MatterGen~\citep{mattergen} &  21.25\% &  73.30\%   & 0.2384 & 3.1751 \\
    \textbf{\Ours (Ours)} & \textbf{100.00\%} & \textbf{100.00\%}   & \textbf{0.0520} & \textbf{0.3701} \\
\bottomrule
\end{tabular}
\end{adjustbox}
\end{table}

\begin{table}[!tb]
\centering
\caption{Common-hardware profiling with a 50-step sampling budget, FP32, batch size 1, and 4 fixed AINC-quench compositions on an A100-80GB GPU. OOM indicates that at least one test case exhausts GPU memory. Further profiling details are given in~\cref{app:efficiency_protocol}.}
\label{tab:runtime_memory}
\small
\setlength{\tabcolsep}{6pt}
\begin{adjustbox}{max width=\linewidth}
\begin{tabular}{lccccc}
\toprule
\multirow{2}{*}{Model} & \multicolumn{5}{c}{Number of atoms} \\
 & In domain & 300 & 600 & 1,000 & 2,000 \\
\midrule
\multicolumn{6}{c}{Sampling time (s)} \\
\midrule
CDVAE~\citep{cdvae} & 0.92 & 0.93 & 1.06 & 1.52 & 3.20 \\
DiffCSP~\citep{diffcsp} & 0.69 & 4.60 & 16.42 & 42.99 & OOM \\
FlowMM~\citep{flowmm} & 0.62 & 2.96 & 10.06 & 27.00 & OOM \\
DM2~\citep{dm2} & 4.22 & 3.30 & 6.11 & 7.42 & 14.87 \\
MatterGen~\citep{mattergen} & 2.74 & 5.89 & 9.42 & OOM & OOM \\
\textbf{\Ours (Ours)} & 1.02 & 1.19 & 1.47 & 1.84 & 3.10 \\
\midrule
\multicolumn{6}{c}{Peak allocated memory (GiB)} \\
\midrule
CDVAE~\citep{cdvae} & 0.10 & 0.29 & 0.75 & 1.95 & 7.87 \\
DiffCSP~\citep{diffcsp} & 0.25 & 1.84 & 6.59 & 16.92 & OOM \\
FlowMM~\citep{flowmm} & 0.76 & 2.69 & 8.49 & 21.10 & OOM \\
DM2~\citep{dm2} & 0.29 & 0.77 & 1.38 & 2.17 & 4.31 \\
MatterGen~\citep{mattergen} & 0.57 & 7.89 & 15.57 & OOM & OOM \\
\textbf{\Ours (Ours)} & 0.17 & 0.32 & 0.53 & 0.81 & 1.52 \\
\bottomrule
\end{tabular}
\end{adjustbox}
\end{table}

\begin{table}[!t]
    \centering
    \caption{SEE extended inference profiles with a nominal 50-step budget on four fixed AINC-quench compositions. Time and peak allocated GPU memory are means across the four completed cases.}
    \label{tab:extended_scaling}
    \small
    \setlength{\tabcolsep}{4pt}
    \begin{adjustbox}{max width=\linewidth}
    \begin{tabular}{cccc}
    \toprule
    Nominal atoms & Realized atoms & Time (s) & Memory (GiB) \\
    \midrule
    2,000 & 2,000--2,016 & 3.10 & 1.52 \\
    4,000 & 4,000--4,032 & 5.82 & 2.94 \\
    8,000 & 7,980--8,000 & 12.05 & 5.77 \\
    \bottomrule
    \end{tabular}
    \end{adjustbox}
\end{table}

\textbf{Experiment Setup.}\quad
Complementing the size extrapolation study on AINC, we evaluate energy-conditioned structure prediction on the SiO$_x$ dataset of \citet{erhard2024siox}, restricted to the Si, SiO, and SiO$_2$ stoichiometries. The dataset spans crystalline, amorphous, quenched, liquid, defected, surface, high-pressure, and small-cluster environments, covering both ordered and highly disordered configurations. We perform a stratified split by structural environment, assigning 8,286/1,038/1,040 structures to the training/validation/test sets while preserving the relative proportion of each environment across the splits. Because structures sharing the same composition may differ markedly in energy and local arrangement depending on their formation route, composition alone is insufficient to specify the target structural distribution. We therefore perform in-domain prediction conditioned jointly on composition and target energy per atom. Under this setting, we compare our \Ours with DM2 and MatterGen.

We report RDF Dist and FCS Dist together with two validity metrics. Pred Val denotes the fraction of test conditions for which structure prediction completes successfully, while Struc Val denotes the fraction of completed predictions whose minimum interatomic distance exceeds $0.5\,\text{\AA}$. Cat--An Dist is omitted because it is not applicable to covalently bonded SiO$_x$ networks.

\begin{figure}[!t]
    \centering
    \includegraphics[width=\linewidth]{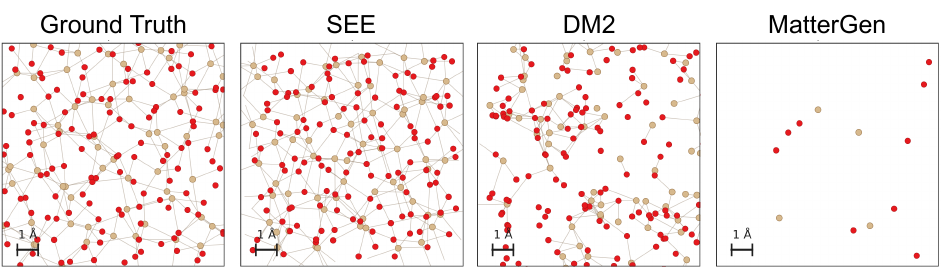}
    \caption{A representative comparison between reference and predicted amorphous \ce{SiO2} structures from the SiO$_x$ test set.}
    \label{fig:siox_case}
\end{figure}

\textbf{Results.}\quad
As shown in~\cref{tab:siox}, our \Ours achieves the highest Pred Val and Struc Val among the compared methods. MatterGen completes structure prediction for only a minority of the test conditions, whereas DM2 completes all predictions but frequently violates the minimum-distance validity criterion. Our \Ours instead combines the highest prediction completion and structural validity with the lowest RDF Dist and FCS Dist, showing that its reliability is accompanied by stronger distributional fidelity. A representative high-pressure amorphous \ce{SiO2} example is shown in~\cref{fig:siox_case}, where the predicted structure by our SEE preserves the disordered network organization of the reference.

To probe structural order beyond pairwise and coordination statistics, \cref{fig:dataset_results}(b) compares the O--Si--O and Si--O--Si bond-angle distributions, which characterize local three-body geometry, together with $n$-membered ring statistics that probe medium-range network topology. Our \Ours reproduces both the reference bond-angle distributions and ring-size statistics more closely than the baselines, indicating improved fidelity in both local coordination geometry and medium-range network structure.

\subsection{\texorpdfstring{Efficiency and Scaling}{Efficiency and Scaling}}
\label{ssec:efficiency}

We compare inference time and peak GPU memory under a common hardware configuration and sampling-step budget. As shown in~\cref{tab:runtime_memory}, SEE maintains low computational cost as system size increases, while several baselines become substantially more expensive or encounter memory limits. CDVAE remains competitive in runtime, but its structural fidelity is substantially lower, highlighting SEE's favorable balance between generation quality and computational cost.

We further evaluate SEE at larger system sizes up to 8,000 atoms (\cref{tab:extended_scaling}). All tested cases complete successfully, with runtime and memory growing approximately linearly over the measured range. These results demonstrate practical scalability beyond the sizes used in the main structural evaluation.

\Needspace{7\baselineskip}
\subsection{\texorpdfstring{Cutoff Sensitivity}{Cutoff Sensitivity}}
\label{ssec:cutoff_sensitivity}

We vary the atom cutoff $r_c\in\{6,8,10\}$, virtual-grid spacing $r_g\in\{4,5,6\}$, and preferred OT radius $r_{\mathrm{OT}}\in\{4,6,8\}$\,\text{\AA}\ one factor at a time around defaults $(8,5,6)$\,\text{\AA}, with fallback $k=8$. \Cref{tab:cutoff_sensitivity} reports RDF Dist from in-domain generation to 2,000 atoms on AINC-quench. Across the tested settings, RDF errors remain broadly stable as system size increases, although the overall error level depends on the chosen radius. Each setting uses a single training run. In particular, we adopt $r_c=8$\,\text{\AA}\ as our default to balance structural fidelity against the higher neighbor-graph and message-passing cost of a larger cutoff such as $r_c=10$\,\text{\AA}.

\begin{table}[!tbp]
\centering
\caption{RDF Dist on AINC-quench across system sizes for different cutoff settings. Defaults are $(r_c,r_g,r_{\mathrm{OT}})=(8,5,6)$\,\AA; each variant changes only the indicated radius. Lower is better; bold marks the best displayed value in each column.}
\label{tab:cutoff_sensitivity}
\small
\setlength{\tabcolsep}{4pt}
\begin{adjustbox}{max width=\linewidth}
\begin{tabular}{lccccc}
\toprule
\multirow{2}{*}{Setting} & \multicolumn{5}{c}{Number of atoms}\\
 & In domain & 300 & 600 & 1,000 & 2,000 \\
\midrule
Default $(8,5,6)$ & 0.0278 & 0.0275 & 0.0288 & 0.0266 & 0.0288 \\
\midrule
$r_c=6$ & 0.0282 & 0.0294 & 0.0278 & 0.0281 & 0.0296 \\
$r_c=10$ & 0.0264 & \textbf{0.0268} & \textbf{0.0269} & \textbf{0.0251} & 0.0275 \\
\midrule
$r_g=4$ & 0.0340 & 0.0342 & 0.0350 & 0.0336 & 0.0350 \\
$r_g=6$ & 0.0292 & 0.0338 & 0.0307 & 0.0306 & 0.0277 \\
\midrule
$r_{\mathrm{OT}}=4$ & \textbf{0.0237} & 0.0272 & 0.0276 & 0.0265 & \textbf{0.0271} \\
$r_{\mathrm{OT}}=8$ & 0.0262 & 0.0274 & 0.0276 & 0.0257 & 0.0282 \\
\bottomrule
\end{tabular}
\end{adjustbox}
\end{table}

\begin{table}[h]
\centering
\caption{RDF Dist on AINC-quench across system sizes. Lower is better; bold marks the best displayed value in each column.}
\label{tab:ablations}
\small
\setlength{\tabcolsep}{4pt}
\begin{adjustbox}{max width=\linewidth}
\begin{tabular}{lccccc}
\toprule
\multirow{2}{*}{Models} & \multicolumn{5}{c}{Number of atoms}\\
 & In domain & 300 & 600 & 1,000 & 2,000 \\
\midrule
\Ours & 0.0278 & \textbf{0.0275} & \textbf{0.0288} & \textbf{0.0266} & \textbf{0.0288} \\
\midrule
\emph{w/o} OT & 0.0376 & 0.0323 & \textbf{0.0288} & 0.0290 & 0.0301 \\
Global OT & 0.0334 & 0.0331 & 0.0360 & 0.0349 & 0.0359 \\
\midrule
\emph{w/o} $N^{1/3}$ scaling & \textbf{0.0254} & 0.2933 & 0.4427 & 0.5126 & 0.5424 \\
\emph{w/o} virtual nodes & 0.0466 & 0.0405 & 0.0410 & 0.0418 & 0.0408 \\
\emph{w/o} fractional bias & 0.0346 & 0.0383 & 0.0392 & 0.0389 & 0.0388 \\
\emph{w/o} Cartesian bias & 0.0327 & 0.0352 & 0.0358 & 0.0327 & 0.0349 \\
\emph{w/o} both geometric biases & 0.0423 & 0.0436 & 0.0439 & 0.0436 & 0.0437 \\
\bottomrule
\end{tabular}
\end{adjustbox}
\end{table}

\subsection{Ablation Studies}
\label{ssec:ablation}

\Cref{tab:ablations} compares all architectural and training variants using RDF Dist from ID to 2,000 atoms. Removing the explicit $N^{1/3}$ cell scaling slightly improves in-domain RDF (0.0254 versus 0.0278), but increases the 2,000-atom error to 0.5424, distinguishing in-domain fitting from size extrapolation. Removing virtual nodes, fractional attention bias, Cartesian attention bias or both biases substantially degrades the structural fidelity of generated samples. Removing OT worsens RDF in most settings, with a tie at 600 atoms at the reported precision.

\section{Conclusion}
\label{sec:conclusion}

We studied size extrapolation for amorphous structure generation, formalizing it as a generative task where a rule learned on small realizations must remain valid at much larger system sizes. To this end, we presented SEE, a size-extrapolative and efficient geometric model that combines explicit cell-size scaling with reusable local structural rules and communication across spatial regions. We also constructed two benchmarks with distributional metrics tailored to amorphous structures, evaluating size extrapolation on AINC and energy-conditioned structural fidelity on SiO$_x$. Across these evaluations, SEE achieves strong structural fidelity relative to diverse generative baselines, with an increasingly pronounced advantage as system sizes extend beyond those encountered during training, while maintaining computational efficiency.

\bibliography{Reference}

\begin{thebibliography}{38}%
\makeatletter
\providecommand \@ifxundefined [1]{%
 \@ifx{#1\undefined}
}%
\providecommand \@ifnum [1]{%
 \ifnum #1\expandafter \@firstoftwo
 \else \expandafter \@secondoftwo
 \fi
}%
\providecommand \@ifx [1]{%
 \ifx #1\expandafter \@firstoftwo
 \else \expandafter \@secondoftwo
 \fi
}%
\providecommand \natexlab [1]{#1}%
\providecommand \enquote  [1]{``#1''}%
\providecommand \bibnamefont  [1]{#1}%
\providecommand \bibfnamefont [1]{#1}%
\providecommand \citenamefont [1]{#1}%
\providecommand \href@noop [0]{\@secondoftwo}%
\providecommand \href [0]{\begingroup \@sanitize@url \@href}%
\providecommand \@href[1]{\@@startlink{#1}\@@href}%
\providecommand \@@href[1]{\endgroup#1\@@endlink}%
\providecommand \@sanitize@url [0]{\catcode `\\12\catcode `\$12\catcode `\&12\catcode `\#12\catcode `\^12\catcode `\_12\catcode `\%12\relax}%
\providecommand \@@startlink[1]{}%
\providecommand \@@endlink[0]{}%
\providecommand \url  [0]{\begingroup\@sanitize@url \@url }%
\providecommand \@url [1]{\endgroup\@href {#1}{\urlprefix }}%
\providecommand \urlprefix  [0]{URL }%
\providecommand \Eprint [0]{\href }%
\providecommand \doibase [0]{https://doi.org/}%
\providecommand \selectlanguage [0]{\@gobble}%
\providecommand \bibinfo  [0]{\@secondoftwo}%
\providecommand \bibfield  [0]{\@secondoftwo}%
\providecommand \translation [1]{[#1]}%
\providecommand \BibitemOpen [0]{}%
\providecommand \bibitemStop [0]{}%
\providecommand \bibitemNoStop [0]{.\EOS\space}%
\providecommand \EOS [0]{\spacefactor3000\relax}%
\providecommand \BibitemShut  [1]{\csname bibitem#1\endcsname}%
\let\auto@bib@innerbib\@empty
\bibitem [{\citenamefont {Merchant}\ \emph {et~al.}(2023)\citenamefont {Merchant}, \citenamefont {Batzner}, \citenamefont {Schoenholz}, \citenamefont {Aykol}, \citenamefont {Cheon},\ and\ \citenamefont {Cubuk}}]{gnome}%
  \BibitemOpen
  \bibfield  {author} {\bibinfo {author} {\bibfnamefont {A.}~\bibnamefont {Merchant}}, \bibinfo {author} {\bibfnamefont {S.}~\bibnamefont {Batzner}}, \bibinfo {author} {\bibfnamefont {S.~S.}\ \bibnamefont {Schoenholz}}, \bibinfo {author} {\bibfnamefont {M.}~\bibnamefont {Aykol}}, \bibinfo {author} {\bibfnamefont {G.}~\bibnamefont {Cheon}},\ and\ \bibinfo {author} {\bibfnamefont {E.~D.}\ \bibnamefont {Cubuk}},\ }\bibfield  {title} {\bibinfo {title} {Scaling deep learning for materials discovery},\ }\href@noop {} {\bibfield  {journal} {\bibinfo  {journal} {Nature}\ }\textbf {\bibinfo {volume} {624}},\ \bibinfo {pages} {80} (\bibinfo {year} {2023})}\BibitemShut {NoStop}%
\bibitem [{\citenamefont {Jiao}\ \emph {et~al.}(2023)\citenamefont {Jiao}, \citenamefont {Huang}, \citenamefont {Lin}, \citenamefont {Han}, \citenamefont {Chen}, \citenamefont {Lu},\ and\ \citenamefont {Liu}}]{diffcsp}%
  \BibitemOpen
  \bibfield  {author} {\bibinfo {author} {\bibfnamefont {R.}~\bibnamefont {Jiao}}, \bibinfo {author} {\bibfnamefont {W.}~\bibnamefont {Huang}}, \bibinfo {author} {\bibfnamefont {P.}~\bibnamefont {Lin}}, \bibinfo {author} {\bibfnamefont {J.}~\bibnamefont {Han}}, \bibinfo {author} {\bibfnamefont {P.}~\bibnamefont {Chen}}, \bibinfo {author} {\bibfnamefont {Y.}~\bibnamefont {Lu}},\ and\ \bibinfo {author} {\bibfnamefont {Y.}~\bibnamefont {Liu}},\ }\bibfield  {title} {\bibinfo {title} {Crystal structure prediction by joint equivariant diffusion},\ }\href@noop {} {\bibfield  {journal} {\bibinfo  {journal} {Advances in Neural Information Processing Systems}\ }\textbf {\bibinfo {volume} {36}},\ \bibinfo {pages} {17464} (\bibinfo {year} {2023})}\BibitemShut {NoStop}%
\bibitem [{\citenamefont {Zeni}\ \emph {et~al.}(2025)\citenamefont {Zeni}, \citenamefont {Pinsler}, \citenamefont {Z{\"u}gner}, \citenamefont {Fowler}, \citenamefont {Horton}, \citenamefont {Fu}, \citenamefont {Wang}, \citenamefont {Shysheya}, \citenamefont {Crabb{\'e}}, \citenamefont {Ueda} \emph {et~al.}}]{mattergen}%
  \BibitemOpen
  \bibfield  {author} {\bibinfo {author} {\bibfnamefont {C.}~\bibnamefont {Zeni}}, \bibinfo {author} {\bibfnamefont {R.}~\bibnamefont {Pinsler}}, \bibinfo {author} {\bibfnamefont {D.}~\bibnamefont {Z{\"u}gner}}, \bibinfo {author} {\bibfnamefont {A.}~\bibnamefont {Fowler}}, \bibinfo {author} {\bibfnamefont {M.}~\bibnamefont {Horton}}, \bibinfo {author} {\bibfnamefont {X.}~\bibnamefont {Fu}}, \bibinfo {author} {\bibfnamefont {Z.}~\bibnamefont {Wang}}, \bibinfo {author} {\bibfnamefont {A.}~\bibnamefont {Shysheya}}, \bibinfo {author} {\bibfnamefont {J.}~\bibnamefont {Crabb{\'e}}}, \bibinfo {author} {\bibfnamefont {S.}~\bibnamefont {Ueda}}, \emph {et~al.},\ }\bibfield  {title} {\bibinfo {title} {A generative model for inorganic materials design},\ }\href@noop {} {\bibfield  {journal} {\bibinfo  {journal} {Nature}\ }\textbf {\bibinfo {volume} {639}},\ \bibinfo {pages} {624} (\bibinfo {year} {2025})}\BibitemShut {NoStop}%
\bibitem [{\citenamefont {Miller}\ \emph {et~al.}(2024)\citenamefont {Miller}, \citenamefont {Chen}, \citenamefont {Sriram},\ and\ \citenamefont {Wood}}]{flowmm}%
  \BibitemOpen
  \bibfield  {author} {\bibinfo {author} {\bibfnamefont {B.~K.}\ \bibnamefont {Miller}}, \bibinfo {author} {\bibfnamefont {R.~T.}\ \bibnamefont {Chen}}, \bibinfo {author} {\bibfnamefont {A.}~\bibnamefont {Sriram}},\ and\ \bibinfo {author} {\bibfnamefont {B.~M.}\ \bibnamefont {Wood}},\ }\bibfield  {title} {\bibinfo {title} {Flowmm: Generating materials with riemannian flow matching},\ }in\ \href@noop {} {\emph {\bibinfo {booktitle} {International Conference on Machine Learning}}}\ (\bibinfo {organization} {PMLR},\ \bibinfo {year} {2024})\ pp.\ \bibinfo {pages} {35664--35686}\BibitemShut {NoStop}%
\bibitem [{\citenamefont {Li}\ \emph {et~al.}(2026)\citenamefont {Li}, \citenamefont {Rong}, \citenamefont {Li}, \citenamefont {Wang}, \citenamefont {Cen}, \citenamefont {Wu}, \citenamefont {Li}, \citenamefont {Li}, \citenamefont {Liu}, \citenamefont {Jiao} \emph {et~al.}}]{elements}%
  \BibitemOpen
  \bibfield  {author} {\bibinfo {author} {\bibfnamefont {M.}~\bibnamefont {Li}}, \bibinfo {author} {\bibfnamefont {Y.}~\bibnamefont {Rong}}, \bibinfo {author} {\bibfnamefont {S.}~\bibnamefont {Li}}, \bibinfo {author} {\bibfnamefont {L.}~\bibnamefont {Wang}}, \bibinfo {author} {\bibfnamefont {J.}~\bibnamefont {Cen}}, \bibinfo {author} {\bibfnamefont {L.}~\bibnamefont {Wu}}, \bibinfo {author} {\bibfnamefont {A.}~\bibnamefont {Li}}, \bibinfo {author} {\bibfnamefont {Z.}~\bibnamefont {Li}}, \bibinfo {author} {\bibfnamefont {Q.}~\bibnamefont {Liu}}, \bibinfo {author} {\bibfnamefont {R.}~\bibnamefont {Jiao}}, \emph {et~al.},\ }\bibfield  {title} {\bibinfo {title} {Agentic fusion of large atomic and language models to accelerate superconductor discovery},\ }\href@noop {} {\bibfield  {journal} {\bibinfo  {journal} {arXiv preprint arXiv:2604.23758}\ } (\bibinfo {year} {2026})}\BibitemShut {NoStop}%
\bibitem [{\citenamefont {Grady}\ \emph {et~al.}(2020)\citenamefont {Grady}, \citenamefont {Wilkinson}, \citenamefont {Randall},\ and\ \citenamefont {Mauro}}]{grady2020emerging}%
  \BibitemOpen
  \bibfield  {author} {\bibinfo {author} {\bibfnamefont {Z.~A.}\ \bibnamefont {Grady}}, \bibinfo {author} {\bibfnamefont {C.~J.}\ \bibnamefont {Wilkinson}}, \bibinfo {author} {\bibfnamefont {C.~A.}\ \bibnamefont {Randall}},\ and\ \bibinfo {author} {\bibfnamefont {J.~C.}\ \bibnamefont {Mauro}},\ }\bibfield  {title} {\bibinfo {title} {Emerging role of non-crystalline electrolytes in solid-state battery research},\ }\href@noop {} {\bibfield  {journal} {\bibinfo  {journal} {Frontiers in Energy Research}\ }\textbf {\bibinfo {volume} {8}},\ \bibinfo {pages} {218} (\bibinfo {year} {2020})}\BibitemShut {NoStop}%
\bibitem [{\citenamefont {Wuttig}\ and\ \citenamefont {Yamada}(2007)}]{wuttig2007phase}%
  \BibitemOpen
  \bibfield  {author} {\bibinfo {author} {\bibfnamefont {M.}~\bibnamefont {Wuttig}}\ and\ \bibinfo {author} {\bibfnamefont {N.}~\bibnamefont {Yamada}},\ }\bibfield  {title} {\bibinfo {title} {Phase-change materials for rewriteable data storage},\ }\href@noop {} {\bibfield  {journal} {\bibinfo  {journal} {Nature materials}\ }\textbf {\bibinfo {volume} {6}},\ \bibinfo {pages} {824} (\bibinfo {year} {2007})}\BibitemShut {NoStop}%
\bibitem [{\citenamefont {Yang}\ and\ \citenamefont {Schwalbe-Koda}(2025)}]{dm2}%
  \BibitemOpen
  \bibfield  {author} {\bibinfo {author} {\bibfnamefont {K.}~\bibnamefont {Yang}}\ and\ \bibinfo {author} {\bibfnamefont {D.}~\bibnamefont {Schwalbe-Koda}},\ }\bibfield  {title} {\bibinfo {title} {A generative diffusion model for amorphous materials},\ }\href@noop {} {\bibfield  {journal} {\bibinfo  {journal} {npj Computational Materials}\ } (\bibinfo {year} {2025})}\BibitemShut {NoStop}%
\bibitem [{\citenamefont {Chen}\ \emph {et~al.}(2026)\citenamefont {Chen}, \citenamefont {Annamareddy}, \citenamefont {Li}, \citenamefont {Morgan},\ and\ \citenamefont {Wang}}]{chen2026physical}%
  \BibitemOpen
  \bibfield  {author} {\bibinfo {author} {\bibfnamefont {Q.}~\bibnamefont {Chen}}, \bibinfo {author} {\bibfnamefont {A.}~\bibnamefont {Annamareddy}}, \bibinfo {author} {\bibfnamefont {Y.-F.}\ \bibnamefont {Li}}, \bibinfo {author} {\bibfnamefont {D.}~\bibnamefont {Morgan}},\ and\ \bibinfo {author} {\bibfnamefont {B.}~\bibnamefont {Wang}},\ }\bibfield  {title} {\bibinfo {title} {Physical-regularized hierarchical generative model for metallic glass structural generation and energy prediction},\ }in\ \href@noop {} {\emph {\bibinfo {booktitle} {Proceedings of the AAAI Conference on Artificial Intelligence}}},\ Vol.~\bibinfo {volume} {40}\ (\bibinfo {year} {2026})\ pp.\ \bibinfo {pages} {83--91}\BibitemShut {NoStop}%
\bibitem [{\citenamefont {Xie}\ \emph {et~al.}(2022)\citenamefont {Xie}, \citenamefont {Fu}, \citenamefont {Ganea}, \citenamefont {Barzilay},\ and\ \citenamefont {Jaakkola}}]{cdvae}%
  \BibitemOpen
  \bibfield  {author} {\bibinfo {author} {\bibfnamefont {T.}~\bibnamefont {Xie}}, \bibinfo {author} {\bibfnamefont {X.}~\bibnamefont {Fu}}, \bibinfo {author} {\bibfnamefont {O.-E.}\ \bibnamefont {Ganea}}, \bibinfo {author} {\bibfnamefont {R.}~\bibnamefont {Barzilay}},\ and\ \bibinfo {author} {\bibfnamefont {T.~S.}\ \bibnamefont {Jaakkola}},\ }\bibfield  {title} {\bibinfo {title} {Crystal diffusion variational autoencoder for periodic material generation},\ }in\ \href@noop {} {\emph {\bibinfo {booktitle} {International Conference on Learning Representations}}}\ (\bibinfo {year} {2022})\BibitemShut {NoStop}%
\bibitem [{\citenamefont {Wooten}\ \emph {et~al.}(1985)\citenamefont {Wooten}, \citenamefont {Winer},\ and\ \citenamefont {Weaire}}]{wooten1985computer}%
  \BibitemOpen
  \bibfield  {author} {\bibinfo {author} {\bibfnamefont {F.}~\bibnamefont {Wooten}}, \bibinfo {author} {\bibfnamefont {K.}~\bibnamefont {Winer}},\ and\ \bibinfo {author} {\bibfnamefont {D.}~\bibnamefont {Weaire}},\ }\bibfield  {title} {\bibinfo {title} {Computer generation of structural models of amorphous si and ge},\ }\href@noop {} {\bibfield  {journal} {\bibinfo  {journal} {Physical review letters}\ }\textbf {\bibinfo {volume} {54}},\ \bibinfo {pages} {1392} (\bibinfo {year} {1985})}\BibitemShut {NoStop}%
\bibitem [{\citenamefont {McGreevy}\ and\ \citenamefont {Pusztai}(1988)}]{mcgreevy1988reverse}%
  \BibitemOpen
  \bibfield  {author} {\bibinfo {author} {\bibfnamefont {R.}~\bibnamefont {McGreevy}}\ and\ \bibinfo {author} {\bibfnamefont {L.}~\bibnamefont {Pusztai}},\ }\bibfield  {title} {\bibinfo {title} {Reverse monte carlo simulation: a new technique for the determination of disordered structures},\ }\href@noop {} {\bibfield  {journal} {\bibinfo  {journal} {Molecular simulation}\ }\textbf {\bibinfo {volume} {1}},\ \bibinfo {pages} {359} (\bibinfo {year} {1988})}\BibitemShut {NoStop}%
\bibitem [{\citenamefont {Van~Beest}\ \emph {et~al.}(1990)\citenamefont {Van~Beest}, \citenamefont {Kramer},\ and\ \citenamefont {Van~Santen}}]{van1990force}%
  \BibitemOpen
  \bibfield  {author} {\bibinfo {author} {\bibfnamefont {B.}~\bibnamefont {Van~Beest}}, \bibinfo {author} {\bibfnamefont {G.~J.}\ \bibnamefont {Kramer}},\ and\ \bibinfo {author} {\bibfnamefont {R.}~\bibnamefont {Van~Santen}},\ }\bibfield  {title} {\bibinfo {title} {Force fields for silicas and aluminophosphates based on ab initio calculations},\ }\href@noop {} {\bibfield  {journal} {\bibinfo  {journal} {Physical review letters}\ }\textbf {\bibinfo {volume} {64}},\ \bibinfo {pages} {1955} (\bibinfo {year} {1990})}\BibitemShut {NoStop}%
\bibitem [{\citenamefont {Deringer}\ and\ \citenamefont {Cs{\'a}nyi}(2017)}]{deringer2017machine}%
  \BibitemOpen
  \bibfield  {author} {\bibinfo {author} {\bibfnamefont {V.~L.}\ \bibnamefont {Deringer}}\ and\ \bibinfo {author} {\bibfnamefont {G.}~\bibnamefont {Cs{\'a}nyi}},\ }\bibfield  {title} {\bibinfo {title} {Machine learning based interatomic potential for amorphous carbon},\ }\href@noop {} {\bibfield  {journal} {\bibinfo  {journal} {Physical Review B}\ }\textbf {\bibinfo {volume} {95}},\ \bibinfo {pages} {094203} (\bibinfo {year} {2017})}\BibitemShut {NoStop}%
\bibitem [{\citenamefont {Deringer}\ \emph {et~al.}(2018)\citenamefont {Deringer}, \citenamefont {Bernstein}, \citenamefont {Bart{\'o}k}, \citenamefont {Cliffe}, \citenamefont {Kerber}, \citenamefont {Marbella}, \citenamefont {Grey}, \citenamefont {Elliott},\ and\ \citenamefont {Cs{\'a}nyi}}]{deringer2018realistic}%
  \BibitemOpen
  \bibfield  {author} {\bibinfo {author} {\bibfnamefont {V.~L.}\ \bibnamefont {Deringer}}, \bibinfo {author} {\bibfnamefont {N.}~\bibnamefont {Bernstein}}, \bibinfo {author} {\bibfnamefont {A.~P.}\ \bibnamefont {Bart{\'o}k}}, \bibinfo {author} {\bibfnamefont {M.~J.}\ \bibnamefont {Cliffe}}, \bibinfo {author} {\bibfnamefont {R.~N.}\ \bibnamefont {Kerber}}, \bibinfo {author} {\bibfnamefont {L.~E.}\ \bibnamefont {Marbella}}, \bibinfo {author} {\bibfnamefont {C.~P.}\ \bibnamefont {Grey}}, \bibinfo {author} {\bibfnamefont {S.~R.}\ \bibnamefont {Elliott}},\ and\ \bibinfo {author} {\bibfnamefont {G.}~\bibnamefont {Cs{\'a}nyi}},\ }\bibfield  {title} {\bibinfo {title} {Realistic atomistic structure of amorphous silicon from machine-learning-driven molecular dynamics},\ }\href@noop {} {\bibfield  {journal} {\bibinfo  {journal} {The journal of physical chemistry letters}\ }\textbf {\bibinfo {volume} {9}},\ \bibinfo {pages} {2879} (\bibinfo {year} {2018})}\BibitemShut {NoStop}%
\bibitem [{\citenamefont {Wu}\ \emph {et~al.}(2026{\natexlab{a}})\citenamefont {Wu}, \citenamefont {Huang}, \citenamefont {Jiao}, \citenamefont {Huang}, \citenamefont {Liu}, \citenamefont {Zhou}, \citenamefont {Sun}, \citenamefont {Liu}, \citenamefont {Sun}, \citenamefont {Ren} \emph {et~al.}}]{dao}%
  \BibitemOpen
  \bibfield  {author} {\bibinfo {author} {\bibfnamefont {L.}~\bibnamefont {Wu}}, \bibinfo {author} {\bibfnamefont {W.}~\bibnamefont {Huang}}, \bibinfo {author} {\bibfnamefont {R.}~\bibnamefont {Jiao}}, \bibinfo {author} {\bibfnamefont {J.}~\bibnamefont {Huang}}, \bibinfo {author} {\bibfnamefont {L.}~\bibnamefont {Liu}}, \bibinfo {author} {\bibfnamefont {Y.}~\bibnamefont {Zhou}}, \bibinfo {author} {\bibfnamefont {H.}~\bibnamefont {Sun}}, \bibinfo {author} {\bibfnamefont {Y.}~\bibnamefont {Liu}}, \bibinfo {author} {\bibfnamefont {F.}~\bibnamefont {Sun}}, \bibinfo {author} {\bibfnamefont {Y.}~\bibnamefont {Ren}}, \emph {et~al.},\ }\bibfield  {title} {\bibinfo {title} {Siamese foundation models for crystal structure prediction},\ }\href@noop {} {\bibfield  {journal} {\bibinfo  {journal} {Nature Communications}\ } (\bibinfo {year} {2026}{\natexlab{a}})}\BibitemShut {NoStop}%
\bibitem [{\citenamefont {Kwon}\ \emph {et~al.}(2024)\citenamefont {Kwon}, \citenamefont {Hsu}, \citenamefont {Sun}, \citenamefont {Jeong}, \citenamefont {Aydin}, \citenamefont {Chapman}, \citenamefont {Chen}, \citenamefont {Lordi}, \citenamefont {Carbone}, \citenamefont {Lu} \emph {et~al.}}]{kwon2024spectroscopy}%
  \BibitemOpen
  \bibfield  {author} {\bibinfo {author} {\bibfnamefont {H.}~\bibnamefont {Kwon}}, \bibinfo {author} {\bibfnamefont {T.}~\bibnamefont {Hsu}}, \bibinfo {author} {\bibfnamefont {W.}~\bibnamefont {Sun}}, \bibinfo {author} {\bibfnamefont {W.}~\bibnamefont {Jeong}}, \bibinfo {author} {\bibfnamefont {F.}~\bibnamefont {Aydin}}, \bibinfo {author} {\bibfnamefont {J.}~\bibnamefont {Chapman}}, \bibinfo {author} {\bibfnamefont {X.}~\bibnamefont {Chen}}, \bibinfo {author} {\bibfnamefont {V.}~\bibnamefont {Lordi}}, \bibinfo {author} {\bibfnamefont {M.~R.}\ \bibnamefont {Carbone}}, \bibinfo {author} {\bibfnamefont {D.}~\bibnamefont {Lu}}, \emph {et~al.},\ }\bibfield  {title} {\bibinfo {title} {Spectroscopy-guided discovery of three-dimensional structures of disordered materials with diffusion models},\ }\href@noop {} {\bibfield  {journal} {\bibinfo  {journal} {Machine Learning: Science and Technology}\ }\textbf {\bibinfo {volume} {5}},\ \bibinfo {pages} {045037} (\bibinfo {year} {2024})}\BibitemShut {NoStop}%
\bibitem [{\citenamefont {Wu}\ \emph {et~al.}(2026{\natexlab{b}})\citenamefont {Wu}, \citenamefont {Jiao}, \citenamefont {Li}, \citenamefont {Li}, \citenamefont {Li}, \citenamefont {Jin},\ and\ \citenamefont {Huang}}]{dmflow}%
  \BibitemOpen
  \bibfield  {author} {\bibinfo {author} {\bibfnamefont {L.}~\bibnamefont {Wu}}, \bibinfo {author} {\bibfnamefont {R.}~\bibnamefont {Jiao}}, \bibinfo {author} {\bibfnamefont {Q.}~\bibnamefont {Li}}, \bibinfo {author} {\bibfnamefont {M.}~\bibnamefont {Li}}, \bibinfo {author} {\bibfnamefont {S.}~\bibnamefont {Li}}, \bibinfo {author} {\bibfnamefont {S.}~\bibnamefont {Jin}},\ and\ \bibinfo {author} {\bibfnamefont {W.}~\bibnamefont {Huang}},\ }\bibfield  {title} {\bibinfo {title} {Dmflow: Disordered materials generation by flow matching},\ }in\ \href@noop {} {\emph {\bibinfo {booktitle} {Proceedings of the 32nd ACM SIGKDD Conference on Knowledge Discovery and Data Mining}}}\ (\bibinfo {year} {2026})\BibitemShut {NoStop}%
\bibitem [{\citenamefont {Yehudai}\ \emph {et~al.}(2021)\citenamefont {Yehudai}, \citenamefont {Fetaya}, \citenamefont {Meirom}, \citenamefont {Chechik},\ and\ \citenamefont {Maron}}]{yehudai2021local}%
  \BibitemOpen
  \bibfield  {author} {\bibinfo {author} {\bibfnamefont {G.}~\bibnamefont {Yehudai}}, \bibinfo {author} {\bibfnamefont {E.}~\bibnamefont {Fetaya}}, \bibinfo {author} {\bibfnamefont {E.}~\bibnamefont {Meirom}}, \bibinfo {author} {\bibfnamefont {G.}~\bibnamefont {Chechik}},\ and\ \bibinfo {author} {\bibfnamefont {H.}~\bibnamefont {Maron}},\ }\bibfield  {title} {\bibinfo {title} {From local structures to size generalization in graph neural networks},\ }in\ \href@noop {} {\emph {\bibinfo {booktitle} {International Conference on Machine Learning}}}\ (\bibinfo {organization} {PMLR},\ \bibinfo {year} {2021})\ pp.\ \bibinfo {pages} {11975--11986}\BibitemShut {NoStop}%
\bibitem [{\citenamefont {Bevilacqua}\ \emph {et~al.}(2021)\citenamefont {Bevilacqua}, \citenamefont {Zhou},\ and\ \citenamefont {Ribeiro}}]{bevilacqua2021size}%
  \BibitemOpen
  \bibfield  {author} {\bibinfo {author} {\bibfnamefont {B.}~\bibnamefont {Bevilacqua}}, \bibinfo {author} {\bibfnamefont {Y.}~\bibnamefont {Zhou}},\ and\ \bibinfo {author} {\bibfnamefont {B.}~\bibnamefont {Ribeiro}},\ }\bibfield  {title} {\bibinfo {title} {Size-invariant graph representations for graph classification extrapolations},\ }in\ \href@noop {} {\emph {\bibinfo {booktitle} {International Conference on Machine Learning}}}\ (\bibinfo {organization} {PMLR},\ \bibinfo {year} {2021})\ pp.\ \bibinfo {pages} {837--851}\BibitemShut {NoStop}%
\bibitem [{\citenamefont {Sanchez-Gonzalez}\ \emph {et~al.}(2020)\citenamefont {Sanchez-Gonzalez}, \citenamefont {Godwin}, \citenamefont {Pfaff}, \citenamefont {Ying}, \citenamefont {Leskovec},\ and\ \citenamefont {Battaglia}}]{sanchez2020learning}%
  \BibitemOpen
  \bibfield  {author} {\bibinfo {author} {\bibfnamefont {A.}~\bibnamefont {Sanchez-Gonzalez}}, \bibinfo {author} {\bibfnamefont {J.}~\bibnamefont {Godwin}}, \bibinfo {author} {\bibfnamefont {T.}~\bibnamefont {Pfaff}}, \bibinfo {author} {\bibfnamefont {R.}~\bibnamefont {Ying}}, \bibinfo {author} {\bibfnamefont {J.}~\bibnamefont {Leskovec}},\ and\ \bibinfo {author} {\bibfnamefont {P.}~\bibnamefont {Battaglia}},\ }\bibfield  {title} {\bibinfo {title} {Learning to simulate complex physics with graph networks},\ }in\ \href@noop {} {\emph {\bibinfo {booktitle} {International Conference on Machine Learning}}}\ (\bibinfo {organization} {PMLR},\ \bibinfo {year} {2020})\ pp.\ \bibinfo {pages} {8459--8468}\BibitemShut {NoStop}%
\bibitem [{\citenamefont {Press}\ \emph {et~al.}(2022)\citenamefont {Press}, \citenamefont {Smith},\ and\ \citenamefont {Lewis}}]{press2022train}%
  \BibitemOpen
  \bibfield  {author} {\bibinfo {author} {\bibfnamefont {O.}~\bibnamefont {Press}}, \bibinfo {author} {\bibfnamefont {N.}~\bibnamefont {Smith}},\ and\ \bibinfo {author} {\bibfnamefont {M.}~\bibnamefont {Lewis}},\ }\bibfield  {title} {\bibinfo {title} {Train short, test long: Attention with linear biases enables input length extrapolation},\ }in\ \href@noop {} {\emph {\bibinfo {booktitle} {International Conference on Learning Representations}}}\ (\bibinfo {year} {2022})\BibitemShut {NoStop}%
\bibitem [{\citenamefont {Polat}\ \emph {et~al.}(2026)\citenamefont {Polat}, \citenamefont {Serpedin}, \citenamefont {Kurban},\ and\ \citenamefont {Kurban}}]{radii}%
  \BibitemOpen
  \bibfield  {author} {\bibinfo {author} {\bibfnamefont {C.}~\bibnamefont {Polat}}, \bibinfo {author} {\bibfnamefont {E.}~\bibnamefont {Serpedin}}, \bibinfo {author} {\bibfnamefont {M.}~\bibnamefont {Kurban}},\ and\ \bibinfo {author} {\bibfnamefont {H.}~\bibnamefont {Kurban}},\ }\bibfield  {title} {\bibinfo {title} {How far can you grow? characterizing the extrapolation frontier of graph generative models for materials science},\ }in\ \href@noop {} {\emph {\bibinfo {booktitle} {Proceedings of the 32nd ACM SIGKDD Conference on Knowledge Discovery and Data Mining}}}\ (\bibinfo {year} {2026})\BibitemShut {NoStop}%
\bibitem [{\citenamefont {Zheng}\ \emph {et~al.}(2024)\citenamefont {Zheng}, \citenamefont {Sivonxay}, \citenamefont {Christensen}, \citenamefont {Gallant}, \citenamefont {Luo}, \citenamefont {McDermott}, \citenamefont {Huck}, \citenamefont {Smedskj{\ae}r},\ and\ \citenamefont {Persson}}]{zheng2024ainc}%
  \BibitemOpen
  \bibfield  {author} {\bibinfo {author} {\bibfnamefont {H.}~\bibnamefont {Zheng}}, \bibinfo {author} {\bibfnamefont {E.}~\bibnamefont {Sivonxay}}, \bibinfo {author} {\bibfnamefont {R.}~\bibnamefont {Christensen}}, \bibinfo {author} {\bibfnamefont {M.}~\bibnamefont {Gallant}}, \bibinfo {author} {\bibfnamefont {Z.}~\bibnamefont {Luo}}, \bibinfo {author} {\bibfnamefont {M.}~\bibnamefont {McDermott}}, \bibinfo {author} {\bibfnamefont {P.}~\bibnamefont {Huck}}, \bibinfo {author} {\bibfnamefont {M.~M.}\ \bibnamefont {Smedskj{\ae}r}},\ and\ \bibinfo {author} {\bibfnamefont {K.~A.}\ \bibnamefont {Persson}},\ }\bibfield  {title} {\bibinfo {title} {The ab initio non-crystalline structure database: empowering machine learning to decode diffusivity},\ }\href@noop {} {\bibfield  {journal} {\bibinfo  {journal} {npj Computational Materials}\ }\textbf {\bibinfo {volume} {10}},\ \bibinfo {pages} {295} (\bibinfo {year} {2024})}\BibitemShut {NoStop}%
\bibitem [{\citenamefont {Erhard}\ \emph {et~al.}(2024)\citenamefont {Erhard}, \citenamefont {Rohrer}, \citenamefont {Albe},\ and\ \citenamefont {Deringer}}]{erhard2024siox}%
  \BibitemOpen
  \bibfield  {author} {\bibinfo {author} {\bibfnamefont {L.~C.}\ \bibnamefont {Erhard}}, \bibinfo {author} {\bibfnamefont {J.}~\bibnamefont {Rohrer}}, \bibinfo {author} {\bibfnamefont {K.}~\bibnamefont {Albe}},\ and\ \bibinfo {author} {\bibfnamefont {V.~L.}\ \bibnamefont {Deringer}},\ }\bibfield  {title} {\bibinfo {title} {Modelling atomic and nanoscale structure in the silicon--oxygen system through active machine learning},\ }\href@noop {} {\bibfield  {journal} {\bibinfo  {journal} {Nature Communications}\ }\textbf {\bibinfo {volume} {15}},\ \bibinfo {pages} {1927} (\bibinfo {year} {2024})}\BibitemShut {NoStop}%
\bibitem [{\citenamefont {Lipman}\ \emph {et~al.}(2023)\citenamefont {Lipman}, \citenamefont {Chen}, \citenamefont {Ben-Hamu}, \citenamefont {Nickel},\ and\ \citenamefont {Le}}]{lipman2023flow}%
  \BibitemOpen
  \bibfield  {author} {\bibinfo {author} {\bibfnamefont {Y.}~\bibnamefont {Lipman}}, \bibinfo {author} {\bibfnamefont {R.~T.}\ \bibnamefont {Chen}}, \bibinfo {author} {\bibfnamefont {H.}~\bibnamefont {Ben-Hamu}}, \bibinfo {author} {\bibfnamefont {M.}~\bibnamefont {Nickel}},\ and\ \bibinfo {author} {\bibfnamefont {M.}~\bibnamefont {Le}},\ }\bibfield  {title} {\bibinfo {title} {Flow matching for generative modeling},\ }in\ \href@noop {} {\emph {\bibinfo {booktitle} {International Conference on Learning Representations}}}\ (\bibinfo {year} {2023})\BibitemShut {NoStop}%
\bibitem [{\citenamefont {Xie}\ and\ \citenamefont {Grossman}(2018)}]{cgcnn}%
  \BibitemOpen
  \bibfield  {author} {\bibinfo {author} {\bibfnamefont {T.}~\bibnamefont {Xie}}\ and\ \bibinfo {author} {\bibfnamefont {J.~C.}\ \bibnamefont {Grossman}},\ }\bibfield  {title} {\bibinfo {title} {Crystal graph convolutional neural networks for an accurate and interpretable prediction of material properties},\ }\href@noop {} {\bibfield  {journal} {\bibinfo  {journal} {Physical review letters}\ }\textbf {\bibinfo {volume} {120}},\ \bibinfo {pages} {145301} (\bibinfo {year} {2018})}\BibitemShut {NoStop}%
\bibitem [{\citenamefont {Gasteiger}\ \emph {et~al.}(2020{\natexlab{a}})\citenamefont {Gasteiger}, \citenamefont {Gro{\ss}},\ and\ \citenamefont {G{\"u}nnemann}}]{dimenet}%
  \BibitemOpen
  \bibfield  {author} {\bibinfo {author} {\bibfnamefont {J.}~\bibnamefont {Gasteiger}}, \bibinfo {author} {\bibfnamefont {J.}~\bibnamefont {Gro{\ss}}},\ and\ \bibinfo {author} {\bibfnamefont {S.}~\bibnamefont {G{\"u}nnemann}},\ }\bibfield  {title} {\bibinfo {title} {Directional message passing for molecular graphs},\ }in\ \href@noop {} {\emph {\bibinfo {booktitle} {International Conference on Learning Representations}}}\ (\bibinfo {year} {2020})\BibitemShut {NoStop}%
\bibitem [{\citenamefont {Gasteiger}\ \emph {et~al.}(2021)\citenamefont {Gasteiger}, \citenamefont {Becker},\ and\ \citenamefont {G{\"u}nnemann}}]{gasteiger2021gemnet}%
  \BibitemOpen
  \bibfield  {author} {\bibinfo {author} {\bibfnamefont {J.}~\bibnamefont {Gasteiger}}, \bibinfo {author} {\bibfnamefont {F.}~\bibnamefont {Becker}},\ and\ \bibinfo {author} {\bibfnamefont {S.}~\bibnamefont {G{\"u}nnemann}},\ }\bibfield  {title} {\bibinfo {title} {Gemnet: Universal directional graph neural networks for molecules},\ }\href@noop {} {\bibfield  {journal} {\bibinfo  {journal} {Advances in Neural Information Processing Systems}\ }\textbf {\bibinfo {volume} {34}},\ \bibinfo {pages} {6790} (\bibinfo {year} {2021})}\BibitemShut {NoStop}%
\bibitem [{\citenamefont {Tong}\ \emph {et~al.}(2024)\citenamefont {Tong}, \citenamefont {FATRAS}, \citenamefont {Malkin}, \citenamefont {Huguet}, \citenamefont {Zhang}, \citenamefont {Rector-Brooks}, \citenamefont {Wolf},\ and\ \citenamefont {Bengio}}]{tong2024improving}%
  \BibitemOpen
  \bibfield  {author} {\bibinfo {author} {\bibfnamefont {A.}~\bibnamefont {Tong}}, \bibinfo {author} {\bibfnamefont {K.}~\bibnamefont {FATRAS}}, \bibinfo {author} {\bibfnamefont {N.}~\bibnamefont {Malkin}}, \bibinfo {author} {\bibfnamefont {G.}~\bibnamefont {Huguet}}, \bibinfo {author} {\bibfnamefont {Y.}~\bibnamefont {Zhang}}, \bibinfo {author} {\bibfnamefont {J.}~\bibnamefont {Rector-Brooks}}, \bibinfo {author} {\bibfnamefont {G.}~\bibnamefont {Wolf}},\ and\ \bibinfo {author} {\bibfnamefont {Y.}~\bibnamefont {Bengio}},\ }\bibfield  {title} {\bibinfo {title} {Improving and generalizing flow-based generative models with minibatch optimal transport},\ }\href@noop {} {\bibfield  {journal} {\bibinfo  {journal} {Transactions on Machine Learning Research}\ } (\bibinfo {year} {2024})}\BibitemShut {NoStop}%
\bibitem [{\citenamefont {Song}\ \emph {et~al.}(2023)\citenamefont {Song}, \citenamefont {Gong}, \citenamefont {Xu}, \citenamefont {Cao}, \citenamefont {Lan}, \citenamefont {Ermon}, \citenamefont {Zhou},\ and\ \citenamefont {Ma}}]{song2023equivariant}%
  \BibitemOpen
  \bibfield  {author} {\bibinfo {author} {\bibfnamefont {Y.}~\bibnamefont {Song}}, \bibinfo {author} {\bibfnamefont {J.}~\bibnamefont {Gong}}, \bibinfo {author} {\bibfnamefont {M.}~\bibnamefont {Xu}}, \bibinfo {author} {\bibfnamefont {Z.}~\bibnamefont {Cao}}, \bibinfo {author} {\bibfnamefont {Y.}~\bibnamefont {Lan}}, \bibinfo {author} {\bibfnamefont {S.}~\bibnamefont {Ermon}}, \bibinfo {author} {\bibfnamefont {H.}~\bibnamefont {Zhou}},\ and\ \bibinfo {author} {\bibfnamefont {W.-Y.}\ \bibnamefont {Ma}},\ }\bibfield  {title} {\bibinfo {title} {Equivariant flow matching with hybrid probability transport for 3d molecule generation},\ }\href@noop {} {\bibfield  {journal} {\bibinfo  {journal} {Advances in Neural Information Processing Systems}\ }\textbf {\bibinfo {volume} {36}},\ \bibinfo {pages} {549} (\bibinfo {year} {2023})}\BibitemShut {NoStop}%
\bibitem [{\citenamefont {Yang}\ \emph {et~al.}(2024)\citenamefont {Yang}, \citenamefont {Hu}, \citenamefont {Zhou}, \citenamefont {Liu}, \citenamefont {Shi}, \citenamefont {Li}, \citenamefont {Li}, \citenamefont {Chen}, \citenamefont {Chen}, \citenamefont {Zeni} \emph {et~al.}}]{mattersim}%
  \BibitemOpen
  \bibfield  {author} {\bibinfo {author} {\bibfnamefont {H.}~\bibnamefont {Yang}}, \bibinfo {author} {\bibfnamefont {C.}~\bibnamefont {Hu}}, \bibinfo {author} {\bibfnamefont {Y.}~\bibnamefont {Zhou}}, \bibinfo {author} {\bibfnamefont {X.}~\bibnamefont {Liu}}, \bibinfo {author} {\bibfnamefont {Y.}~\bibnamefont {Shi}}, \bibinfo {author} {\bibfnamefont {J.}~\bibnamefont {Li}}, \bibinfo {author} {\bibfnamefont {G.}~\bibnamefont {Li}}, \bibinfo {author} {\bibfnamefont {Z.}~\bibnamefont {Chen}}, \bibinfo {author} {\bibfnamefont {S.}~\bibnamefont {Chen}}, \bibinfo {author} {\bibfnamefont {C.}~\bibnamefont {Zeni}}, \emph {et~al.},\ }\bibfield  {title} {\bibinfo {title} {Mattersim: A deep learning atomistic model across elements, temperatures and pressures},\ }\href@noop {} {\bibfield  {journal} {\bibinfo  {journal} {arXiv preprint arXiv:2405.04967}\ } (\bibinfo {year} {2024})}\BibitemShut {NoStop}%
\bibitem [{\citenamefont {Loshchilov}\ and\ \citenamefont {Hutter}(2019)}]{loshchilov2019adamw}%
  \BibitemOpen
  \bibfield  {author} {\bibinfo {author} {\bibfnamefont {I.}~\bibnamefont {Loshchilov}}\ and\ \bibinfo {author} {\bibfnamefont {F.}~\bibnamefont {Hutter}},\ }\bibfield  {title} {\bibinfo {title} {Decoupled weight decay regularization},\ }in\ \href@noop {} {\emph {\bibinfo {booktitle} {International Conference on Learning Representations}}}\ (\bibinfo {year} {2019})\BibitemShut {NoStop}%
\bibitem [{\citenamefont {Gasteiger}\ \emph {et~al.}(2020{\natexlab{b}})\citenamefont {Gasteiger}, \citenamefont {Giri}, \citenamefont {Margraf},\ and\ \citenamefont {G{\"u}nnemann}}]{gasteiger2020dimenetpp}%
  \BibitemOpen
  \bibfield  {author} {\bibinfo {author} {\bibfnamefont {J.}~\bibnamefont {Gasteiger}}, \bibinfo {author} {\bibfnamefont {S.}~\bibnamefont {Giri}}, \bibinfo {author} {\bibfnamefont {J.~T.}\ \bibnamefont {Margraf}},\ and\ \bibinfo {author} {\bibfnamefont {S.}~\bibnamefont {G{\"u}nnemann}},\ }\bibfield  {title} {\bibinfo {title} {Fast and uncertainty-aware directional message passing for non-equilibrium molecules},\ }in\ \href@noop {} {\emph {\bibinfo {booktitle} {Machine Learning for Molecules Workshop at NeurIPS}}}\ (\bibinfo {year} {2020})\BibitemShut {NoStop}%
\bibitem [{\citenamefont {Pan}\ \emph {et~al.}(2021)\citenamefont {Pan}, \citenamefont {Ganose}, \citenamefont {Horton}, \citenamefont {Aykol}, \citenamefont {Persson}, \citenamefont {Zimmermann},\ and\ \citenamefont {Jain}}]{pan2021crystalnn}%
  \BibitemOpen
  \bibfield  {author} {\bibinfo {author} {\bibfnamefont {H.}~\bibnamefont {Pan}}, \bibinfo {author} {\bibfnamefont {A.~M.}\ \bibnamefont {Ganose}}, \bibinfo {author} {\bibfnamefont {M.}~\bibnamefont {Horton}}, \bibinfo {author} {\bibfnamefont {M.}~\bibnamefont {Aykol}}, \bibinfo {author} {\bibfnamefont {K.~A.}\ \bibnamefont {Persson}}, \bibinfo {author} {\bibfnamefont {N.~E.~R.}\ \bibnamefont {Zimmermann}},\ and\ \bibinfo {author} {\bibfnamefont {A.}~\bibnamefont {Jain}},\ }\bibfield  {title} {\bibinfo {title} {Benchmarking coordination number prediction algorithms on inorganic crystal structures},\ }\href@noop {} {\bibfield  {journal} {\bibinfo  {journal} {Inorganic Chemistry}\ }\textbf {\bibinfo {volume} {60}},\ \bibinfo {pages} {1590} (\bibinfo {year} {2021})}\BibitemShut {NoStop}%
\bibitem [{\citenamefont {Kingma}\ and\ \citenamefont {Ba}(2015)}]{kingma2015adam}%
  \BibitemOpen
  \bibfield  {author} {\bibinfo {author} {\bibfnamefont {D.~P.}\ \bibnamefont {Kingma}}\ and\ \bibinfo {author} {\bibfnamefont {J.}~\bibnamefont {Ba}},\ }\bibfield  {title} {\bibinfo {title} {{Adam}: A method for stochastic optimization},\ }in\ \href@noop {} {\emph {\bibinfo {booktitle} {International Conference on Learning Representations}}}\ (\bibinfo {year} {2015})\BibitemShut {NoStop}%
\bibitem [{\citenamefont {Batzner}\ \emph {et~al.}(2022)\citenamefont {Batzner}, \citenamefont {Musaelian}, \citenamefont {Sun}, \citenamefont {Geiger}, \citenamefont {Mailoa}, \citenamefont {Kornbluth}, \citenamefont {Molinari}, \citenamefont {Smidt},\ and\ \citenamefont {Kozinsky}}]{batzner2022nequip}%
  \BibitemOpen
  \bibfield  {author} {\bibinfo {author} {\bibfnamefont {S.}~\bibnamefont {Batzner}}, \bibinfo {author} {\bibfnamefont {A.}~\bibnamefont {Musaelian}}, \bibinfo {author} {\bibfnamefont {L.}~\bibnamefont {Sun}}, \bibinfo {author} {\bibfnamefont {M.}~\bibnamefont {Geiger}}, \bibinfo {author} {\bibfnamefont {J.~P.}\ \bibnamefont {Mailoa}}, \bibinfo {author} {\bibfnamefont {M.}~\bibnamefont {Kornbluth}}, \bibinfo {author} {\bibfnamefont {N.}~\bibnamefont {Molinari}}, \bibinfo {author} {\bibfnamefont {T.~E.}\ \bibnamefont {Smidt}},\ and\ \bibinfo {author} {\bibfnamefont {B.}~\bibnamefont {Kozinsky}},\ }\bibfield  {title} {\bibinfo {title} {{E(3)}-equivariant graph neural networks for data-efficient and accurate interatomic potentials},\ }\href@noop {} {\bibfield  {journal} {\bibinfo  {journal} {Nature Communications}\ }\textbf {\bibinfo {volume} {13}},\ \bibinfo {pages} {2453} (\bibinfo {year} {2022})}\BibitemShut {NoStop}%
\bibitem [{\citenamefont {Larsen}\ \emph {et~al.}(2017)\citenamefont {Larsen}, \citenamefont {Mortensen}, \citenamefont {Blomqvist}, \citenamefont {Castelli} \emph {et~al.}}]{larsen2017ase}%
  \BibitemOpen
  \bibfield  {author} {\bibinfo {author} {\bibfnamefont {A.~H.}\ \bibnamefont {Larsen}}, \bibinfo {author} {\bibfnamefont {J.~J.}\ \bibnamefont {Mortensen}}, \bibinfo {author} {\bibfnamefont {J.}~\bibnamefont {Blomqvist}}, \bibinfo {author} {\bibfnamefont {I.~E.}\ \bibnamefont {Castelli}}, \emph {et~al.},\ }\bibfield  {title} {\bibinfo {title} {The atomic simulation environment---a {Python} library for working with atoms},\ }\href@noop {} {\bibfield  {journal} {\bibinfo  {journal} {Journal of Physics: Condensed Matter}\ }\textbf {\bibinfo {volume} {29}},\ \bibinfo {pages} {273002} (\bibinfo {year} {2017})}\BibitemShut {NoStop}%
\end{thebibliography}%

\StartAppendices
\section{Experiment Details}
\label{app:experiment_details}

\subsection{\texorpdfstring{SEE Training and Sampling Configuration}{SEE Training and Sampling Configuration}}

The archived AINC models use six SEE-Net layers with a hidden dimension 512, 256-dimensional time embeddings, 128 sinusoidal frequencies, and 64 Cartesian radial features for virtual-node attention. Geometric and local OT settings use $r_c = 8\,\text{\AA}$, $r_g = 5\,\text{\AA}$, $r_{\mathrm{OT}} = 6\,\text{\AA}$, fallback $k = 8$, non-candidate penalty $10^4$, and no RDF loss. Models are trained with AdamW~\citep{loshchilov2019adamw} ($\text{lr}=10^{-4}$, weight decay $0.01$, batch size 32) for up to 1,000 epochs with a cosine schedule down to $10^{-6}$, EMA decay $0.999$, validation every 5 epochs, and seed 42. Fidelity sampling uses 1,000 flow steps with atom--atom neighbor lists rebuilt every 10 steps; efficiency profiling uses 50 steps (\cref{ssec:efficiency}).

\subsection{Implementation Details}
\textbf{Random Baseline.}\quad Coordinates are sampled uniformly within the ground-truth cell $\mL_{\mathrm{gt}}$, preserving composition and cell while removing structural correlations as a non-triviality baseline.

\textbf{Shared Baseline Settings.}\quad CDVAE~\citep{cdvae}, DiffCSP~\citep{diffcsp}, FlowMM~\citep{flowmm}, MatterGen~\citep{mattergen}, and DM2~\citep{dm2} are trained separately on AINC-melt and AINC-quench, and reused directly for size extrapolation. For fidelity evaluation, we generate one structure per test condition with fixed atom count and element types. All models predict coordinates; DM2 uses the reference cell, while the other four predict the cell. For size extrapolation to nominal targets of 300, 600, 1,000, or 2,000 atoms, CDVAE, DiffCSP, FlowMM, and DM2 repeat the element list by the nearest positive integer multiple (exact stoichiometry), whereas MatterGen rescales and rounds elemental counts to match the target atom count (approximate stoichiometry).

\textbf{CDVAE~\citep{cdvae}.}\quad Four-block DimeNet++~\citep{gasteiger2020dimenetpp} encoder (CrystalNN~\citep{pan2021crystalnn} graphs) and GemNet-T~\citep{gasteiger2021gemnet} decoder (7\,\text{\AA} cutoff, up to 20 neighbors), both with 128 hidden channels and a 256-dimensional latent space. Trained with Adam~\citep{kingma2015adam} ($\text{lr}=10^{-5}$, up to 1,000 epochs, batch size 64 on AINC-melt and 8 on AINC-quench; coordinate/lattice weights 10, KL weight 0.01, property head disabled; validated every 10 epochs). Sampling runs 50 Langevin noise levels (10 to $0.01$, base step $10^{-5}$) with 20 updates per level (1,000 for AINC-quench at 300 atoms).

\textbf{DiffCSP~\citep{diffcsp}.}\quad Six-layer CSPNet (512 hidden channels, 256-dimensional time embeddings, 128 distance frequencies, fully connected graphs). Trained with Adam (fixed $\text{lr}=2\times 10^{-4}$, batch size 32, 1,000 epochs, equal coordinate/lattice weights, validated every 5 epochs; final checkpoint used). Sampling uses 1,000 predictor--corrector steps with a cosine lattice schedule, coordinate noise $0.005$--$0.5$, and corrector step $10^{-5}$.

\textbf{FlowMM~\citep{flowmm}.}\quad Composition-conditioned flat-torus flow matching with lattice parameters and a six-layer CSPNet backbone. Trained with AdamW ($\text{lr}=3\times 10^{-4}$, zero weight decay, batch size 16; up to 1,000 epochs on AINC-melt and 2,000 on AINC-quench; cosine decay to $10^{-5}$, EMA decay $0.999$, coordinate-to-lattice loss ratio $400{:}1$, validated every 5 epochs). Sampling uses 1,000 Euler steps without annealing.

\textbf{MatterGen~\citep{mattergen}.}\quad CSP setup with a four-block GemNet-T denoiser (512-dimensional atom/edge embeddings, 7\,\text{\AA} cutoff, max 50 neighbors). Trained with Adam ($\text{lr}=10^{-4}$, multiplied by $0.6$ after 100 stagnant epochs down to $10^{-6}$; position/cell weights $0.1$ and $1$) for 1,000 epochs on AINC-melt (batch size 6) and AINC-quench (batch size 8, 4-step accumulation), and up to 500 epochs on SiO$_x$ (batch size 1, checkpoint at epoch 435, embedding standardized energy/atom with dropout $0.2$). Sampling uses 1,000 predictor--corrector steps (1 corrector step, position/cell SNR $0.4/0.2$, guidance scale $0$). Large-system inference uses chunked periodic message passing, CPU graph construction, and a periodic-image cap of 2 per direction instead of 5, skipping failed runs without retries (221/1,040 conditions completed on SiO$_x$, i.e., $21.25\%$).

\textbf{DM2~\citep{dm2}.}\quad Coordinate denoiser with three NequIP~\citep{batzner2022nequip} layers (5\,\text{\AA} cutoff; radial widths 16 and 64), using $460\times 0e + 230\times 1e$ features on AINC and $64\times 0e + 32\times 1e$ on SiO$_x$. Trained with AdamW ($\text{lr}=2\times 10^{-4}$, weight decay $10^{-4}$, Gaussian noise $\sigma \sim \mathcal{U}(0.001, 0.75)\,\text{\AA}$, validated every epoch) for 1,000 epochs on AINC (batch size 16) and 500 epochs on SiO$_x$ (batch size 128). AINC-melt is unconditional, AINC-quench conditions on $\log_{10}T$ ($T$ in K), and SiO$_x$ conditions on unscaled energy per atom. Sampling runs 1,000 unit-scale displacement-subtraction steps from uniform fractional coordinates with per-step graph rebuild and wrapping (GPU minimum-image for AINC-melt; CPU/ASE~\citep{larsen2017ase} for AINC-quench and SiO$_x$). Extrapolation scales reference cell lengths by $(N^*/N)^{1/3}$ with fixed angles.

\subsection{\texorpdfstring{Efficiency Benchmarking Protocol}{Efficiency Benchmarking Protocol}}
\label{app:efficiency_protocol}

All methods are profiled on one NVIDIA A100-80GB GPU in FP32 (batch size 1, 50 steps) on four fixed AINC-quench compositions. We measure CUDA-synchronized runtime over graph and coordinate updates (excluding loading) and peak GPU memory in GiB.

Table entries average completed runs over the four compositions, while any out-of-memory error is reported as OOM (as for DiffCSP at 2,000 atoms). MatterGen is evaluated without its large-system memory-oriented inference modifications.

Because step counts differ in network calls, 50 steps gauge implementation cost rather than matched quality or equal evaluations. Fidelity tests use their own schedules. Across nominal 2,000 to 8,000 atoms, SEE shows log--log time and memory exponents of 0.98 and 0.96, while virtual-node attention remains quadratic in virtual nodes.

\section{\texorpdfstring{Additional Validation Details}{Additional Validation Details}}
\label{app:validation_details}

\subsection{\texorpdfstring{MatterSim Evaluation Coverage}{MatterSim Evaluation Coverage}}

All single-point comparisons use the same frozen MatterSim-5M checkpoint for generated and reference structures, without relaxation or fine-tuning. Wasserstein distances are computed over per-structure scalar values, using the corresponding dataset and reference indices. For DM2-melt, the finite energy/force output counts are 348, 291, 277, and 249 out of 486 attempted evaluations at ID/300/600/1,000 atoms. The corresponding evaluator-error counts are 0/3/183/209 and non-finite counts are 138/192/26/28. Evaluator failures and non-finite results are not counted as valid physical predictions. Distances on the remaining finite subset are conditioned on that subset. DM2-quench has finite archived results for all 80 conditions at each reported scale, paired with the quench reference ensemble.

The AINC-melt MatterGen outputs at 600 and 1,000 atoms, and AINC-quench outputs at 1,000 atoms use chunked periodic graph construction and message passing for memory-limited inference, without retraining. This uses a center-plus-six-face-neighbor periodic-image graph variant.

\subsection{\texorpdfstring{Reciprocal-Space Structure Across System Sizes}{Reciprocal-Space Structure Across System Sizes}}
\label{app:reciprocal_details}

To examine information beyond local coordination statistics, we compute the unit-weight number--number static structure factor $S(q)$ for 80 AINC-quench test conditions from ID to nominal 8,000-atom generations. Its reciprocal-space density modes are proportional to $\frac{1}{N}\big|\sum_j\exp(i\mathbf q\cdot\mathbf x_j)\big|^2$, radially averaged over nonzero periodic-cell wavevectors. For each condition, we compare adjacent sizes over the common interval $q=1$--$5\,\text{\AA}^{-1}$ using a normalized $L_2$ distance and report test-condition medians.

For curves $a_b$ and $c_b$ over common valid bins $b$, the normalized distance is
\begin{equation}
 D(a,c)=\frac{\sqrt{\langle(a_b-c_b)^2\rangle_b}}
 {\max\{\sqrt{\langle(a_b^2+c_b^2)/2\rangle_b},10^{-12}\}}.
\end{equation}

As shown in~\cref{tab:structure_factor_scaling}, median $q_{\min}$ decreases from 0.4894 to 0.1142\,\text{\AA}$^{-1}$, extending the corresponding wavelength $2\pi/q_{\min}$ from approximately 12.8 to 55.0\,\text{\AA}. Meanwhile, the median adjacent-size distance decreases from 0.1624 to 0.0288. The first trend quantifies the additional wavelength range made accessible by a larger cell; the second supports empirical size consistency on the shared comparison interval. These measurements on the shared interval do not establish low-$q$ convergence or validate the newly accessible longer-wavelength correlations against independent large-system references.

\begin{table}[H]
\centering
\caption{SEE structure-factor scaling over 80 AINC-quench test conditions. Values are test-condition medians. $D$ compares adjacent nominal scales on the common interval $q=1$--$5$\,\AA$^{-1}$.}
\label{tab:structure_factor_scaling}
\small
\setlength{\tabcolsep}{4pt}
\begin{adjustbox}{max width=\linewidth}
\begin{tabular}{ccc}
\toprule
Number of atoms & $q_{\min}$ (\AA$^{-1}$) & $D(S_{\mathrm{prev}},S_N)$ \\
\midrule
In domain & 0.4894 & -- \\
300 & 0.3394 & 0.1624 \\
600 & 0.2694 & 0.1031 \\
1,000 & 0.2272 & 0.0722 \\
2,000 & 0.1813 & 0.0554 \\
4,000 & 0.1439 & 0.0389 \\
8,000 & 0.1142 & 0.0288 \\
\bottomrule
\end{tabular}
\end{adjustbox}
\end{table}

\end{document}